\documentclass{article}
\usepackage{iclr2027_conference,times}

\usepackage{amsmath,amsfonts,bm}

\def\eqref#1{equation~\ref{#1}}

\def\1{\bm{1}}

\DeclareMathAlphabet{\mathsfit}{\encodingdefault}{\sfdefault}{m}{sl}
\SetMathAlphabet{\mathsfit}{bold}{\encodingdefault}{\sfdefault}{bx}{n}

\usepackage[utf8]{inputenc}
\usepackage[T1]{fontenc}
\usepackage{hyperref}
\hypersetup{hidelinks}
\usepackage{url}
\usepackage{booktabs}
\usepackage{amsmath}
\usepackage{amsfonts}
\usepackage{nicefrac}
\usepackage{microtype}
\usepackage{xcolor}
\usepackage{graphicx}
\usepackage{wrapfig}
\usepackage{tikz}
\usepackage{pgfplots}
\usepackage{placeins}
\usepgfplotslibrary{statistics}
\usetikzlibrary{arrows.meta,positioning}
\pgfplotsset{compat=1.18}

\title{Gradient Eligibility Is Not Learning Utility:\\
Hidden Curricula in Vision-Language RL}

\author{%
  Yujin Jo\textsuperscript{1}\thanks{Work done during internship at LG AI Research.} \quad
  Hyunjik Jo\textsuperscript{2} \quad
  Yireun Kim\textsuperscript{2} \quad
  Jinsik Lee\textsuperscript{2} \quad
  Taesup Kim\textsuperscript{1}\thanks{Corresponding author.} \\
  \textsuperscript{1}Seoul National University \quad
  \textsuperscript{2}LG AI Research \\
}

\iclrfinalcopy
\begin{document}
\maketitle

\begin{abstract}
Outcome-based reinforcement learning with group-relative advantages
is a common approach to improving reasoning in vision--language models.
In GRPO with binary correctness rewards, only mixed groups containing
both correct and incorrect responses provide a relative correctness
signal. Dynamic sampling keeps these groups and generates more to fill
each training batch.
We formalize how queries that keep producing mixed groups accumulate
more updates, creating a hidden curriculum that can shift the task
mixture used for updates even when the nominal data mixture stays fixed.
To predict this persistence before RL, we propose \emph{response demand}:
the median thinking-token length from a fixed probe VLM.
Demand predicts persistence beyond the target model's initial success
rate. Greater persistence, however, does not guarantee greater learning
gains.
In matched three-seed interventions on Qwen3-VL-2B-Thinking,
high-demand pools pass the filter more often and consume
$1.68$--$2.12\times$ as many generated tokens as low-demand pools
at the same update budget.
Starting from the base checkpoint, low-demand training yields
$2.17$ percentage points greater held-out pass@$1$ gains.
To make allocation an explicit choice, we propose a lightweight
inverse-acceptance controller that adjusts sampling using past
acceptance rates, without changing the filter.
It reduces deviation from a chosen target allocation by
$55$--$62\%$ across three seeds at comparable generation cost.
Experiments spanning Qwen and MiMo-VL families and
2B--7B targets reproduce the demand--persistence pattern.
Response demand helps anticipate persistence and generation cost,
while measured learning gains are needed to assess the value
of any allocation.

\end{abstract}

\section{Introduction}
\label{sec:introduction}

Reinforcement learning (RL) has become a common approach to improving
reasoning in language and vision--language models
\citep{shao2024deepseekmath,liu2025drgrpo,zheng2025gspo}.
Unlike supervised fine-tuning on fixed targets, online RL repeatedly
generates responses to obtain learning signals.
The value of this generation budget depends on whether the resulting
updates improve the model.
In Group Relative Policy Optimization (GRPO), the policy generates
several responses to each query and compares each response's reward
with the group average to compute its advantage
\citep{shao2024deepseekmath}.
With binary correctness rewards, only \emph{mixed} groups containing
both correct and incorrect responses provide nonzero
correctness-based advantages.
During training, some queries become consistently correct,
some repeatedly fail, and others continue to produce mixed groups.
We call this continued production of mixed groups \emph{persistence}.

Building on GRPO, DAPO introduces \emph{dynamic sampling}
\citep{yu2025dapo}.
It discards all-correct and all-incorrect groups and generates
additional response groups until the update batch is filled
with mixed groups.
The generation cost of filling each batch depends on response
length and filter acceptance rates.
Repeated filtering can concentrate updates on persistent queries,
creating a \emph{hidden curriculum} even when the nominal data
mixture stays fixed.
This selection matters in general-purpose vision--language RL,
where chart understanding, spatial reasoning, mathematics,
and science share one policy and training budget
\citep{shen2025vlmr1,zhan2025visionr1,wang2025papo,
glm2025vlthinking,kimiteam2026k25}.
Before attributing uneven progress across tasks to interactions
between their objectives \citep{ma2025vtriune,sarch2026vero},
we need to know which queries actually reach the optimizer.
When task families differ in persistence, filtering can change
the task mixture used for updates, even though the filter
never uses task labels.

Our central question is:
\emph{Do queries that keep producing mixed groups offer greater
learning opportunities, or do their outcomes simply remain variable?}
We address this question in two steps: predicting persistence
before RL, then testing whether training on more persistent
queries produces greater held-out gains.
First, we propose \emph{response demand} as a proxy for how much
deliberation a query elicits from a model.
We measure it before RL as the median thinking-token length
generated by a fixed probe VLM.
Higher-demand queries tend to remain mixed for longer.
Including demand improves prediction of persistence beyond
the target model's initial success rate
(\emph{initial solvability}).

Second, we test whether training on more persistent queries
produces greater held-out gains at the same update budget.
We compare low- and high-demand pools matched on observed
starting success rates, task categories, and answer formats.
In our main Qwen interventions, high-demand pools pass the filter
more often and consume $1.68$--$2.12\times$ as many generated
response tokens as low-demand pools, without greater held-out gains.
When training starts from the base checkpoint, low-demand training
achieves $2.17$ percentage points greater pass@$1$ gains on the
held-out evaluation panel, averaged over three training seeds.
At comparable generation budgets, cheaper rollouts support useful
additional updates, improving overall pass@$1$ in a single-seed
Qwen comparison and perception pass@$1$ in both MiMo training seeds.
Our broader empirical study spans Qwen and MiMo-VL families,
target models ranging from 2B to 7B parameters, Instruct and
Thinking policies, and multiple training pools.

These results motivate explicit control over which queries
receive updates.
As a first step, we test whether a chosen allocation can be
realized despite unequal filter acceptance.
We use equal shares across demand levels as a diagnostic target.
Our lightweight inverse-acceptance controller samples more queries
from demand levels with lower past acceptance rates, while leaving
the mixed-group filter unchanged.
Across three Qwen training seeds and a separate MiMo experiment,
we demonstrate allocation control at comparable or lower
training-generation cost.
This provides a practical tool for testing how allocation should
adapt to demand, success rates, and measured learning gains.

Our contributions are:
\begin{itemize}
  \item \textbf{Formalizing the hidden curriculum.}
  We formalize how differences in mixed-group production become
  unequal shares of training updates under dynamic sampling.

  \item \textbf{Predicting persistence and testing its learning value.}
  We introduce response demand to predict persistence and show
  that less persistent training pools can yield greater held-out
  gains at lower generation cost.

  \item \textbf{Control over training allocation.}
  We develop a past-only inverse-acceptance controller that steers
  accepted exposure toward a chosen target across training seeds
  and model families.
\end{itemize}

\section{Eligibility and Response Demand}
\label{sec:framework}

\subsection{Eligibility and Persistence}
\label{sec:eligibility-kernel}

For binary correctness rewards $r_i\in\{0,1\}$, GRPO computes
a group-relative advantage
$\hat a_i=(r_i-\bar r)/(\sigma_r+\epsilon)$,
where $\bar r$ and $\sigma_r$ are the group's reward mean and
standard deviation, and $\epsilon>0$ stabilizes the denominator.
If all responses are correct or all are incorrect, these advantages
are zero. Only \emph{mixed} groups containing both outcomes have
nonzero correctness-based advantages.
We call this \emph{gradient eligibility}.

Let $p_t(q)$ be the probability of a correct answer to query $q$
under policy $\pi_t$.
For $G\geq2$ independent rollouts conditional on the query and
policy, the probability of a mixed group is
\begin{equation}
A_G(p)=1-p^G-(1-p)^G,\qquad p=p_t(q).
\label{eq:eligibility-kernel}
\end{equation}
The subtracted terms are the probabilities of all-correct and
all-incorrect groups.
Eligibility is most likely at $p=1/2$ and impossible at $p=0$
or $p=1$.
Here, eligibility concerns the correctness reward.
Other reward terms can provide separate signals.

For a fixed group size, queries with the same current success rate
have the same probability of producing a mixed group.
As training progresses, however, their success rates can evolve
differently, reflecting how the model's evolving capabilities
interact with each query's visual content and reasoning requirements.
Some queries come to produce consistently correct or incorrect
responses, while others keep producing both outcomes.
We use \emph{persistence} to describe the continued production
of mixed groups across training.
We measure persistence using \emph{mixed occupancy}: the fraction
of a query's generated groups that are mixed during a given
training window.
We count all generated groups, including those discarded by
filtering. Mixed groups do not need to occur consecutively.

\subsection{Response Demand Beyond Success Rates}
\label{sec:qualitative-map}

In RL data selection, difficulty is often measured by the target
policy's success rate.
Offline, initial solvability $s_0(q)$ records its observed success
rate before our RL runs.
Online, success rates track the policy as training progresses.
Both describe performance at a particular policy state and help
estimate whether a query will produce a mixed group.
We ask a further question: among queries with similar initial
solvability, which will keep producing mixed groups during
training, and at what generation cost?

To study this question, we use \emph{response demand} $D(q)$
as a complementary proxy for how much deliberation a query
elicits from a fixed reference model.
It is the median thinking-token length across correct and
incorrect responses generated before RL by a probe VLM.
Long thinking may reflect reasoning, uncertainty, repeated
checking, or response style.

A fixed probe provides a common reference that can be reused
across target policies.
Its additional predictive value depends on how much information
the target's own response length already provides.
Appendix~\ref{app:probe} examines this comparison across targets.
We denote increasing response-demand quartiles by $D_1$--$D_4$.

\begin{figure}[!t]
\centering
\begingroup
\definecolor{qualhigh}{HTML}{B24C3D}
\definecolor{quallow}{HTML}{3D6FA3}
\setlength{\fboxsep}{2pt}
\setlength{\fboxrule}{0.8pt}
\setlength{\tabcolsep}{2pt}

\newcommand{\qualstripcard}[5]{%
  \fcolorbox{#1}{white}{%
    \begin{minipage}[b][37mm][t]{.218\linewidth}
      \centering
      \parbox[c][20mm][c]{\linewidth}{%
        \centering
        \includegraphics[width=\linewidth,height=20mm,keepaspectratio]{#2}%
      }\par
      \vspace{1mm}%
      {\raggedright\scriptsize #3\par}
      \vfill
      {\raggedright\scriptsize\color{black!80}%
        Target: $s_0=#4$\par
        Probe: $D=#5$ tokens\par}
    \end{minipage}%
  }%
}

\begin{tabular}{@{}cc@{\hspace{5pt}}cc@{}}
  \multicolumn{2}{c}{\bfseries\textcolor{qualhigh}{High response demand}}
  & \multicolumn{2}{c}{\bfseries\textcolor{quallow}{Low response demand}} \\[1pt]
  \scriptsize\bfseries Low $s_0$ & \scriptsize\bfseries High $s_0$
  & \scriptsize\bfseries Low $s_0$ & \scriptsize\bfseries High $s_0$ \\[1pt]
  \qualstripcard{qualhigh}{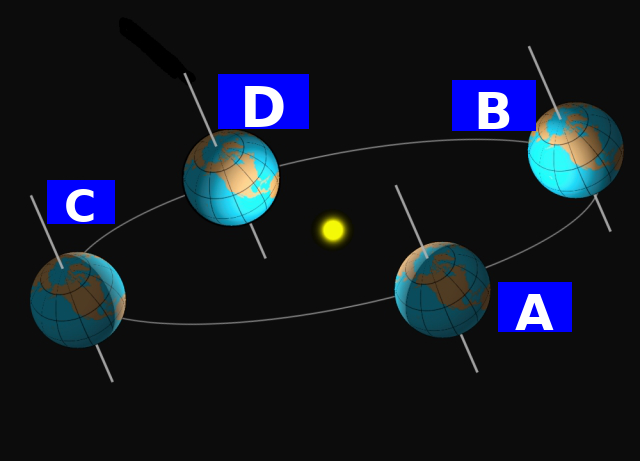}
    {Which part represents the summer solstice?}{.188}{4.3k}
  &
  \qualstripcard{qualhigh}{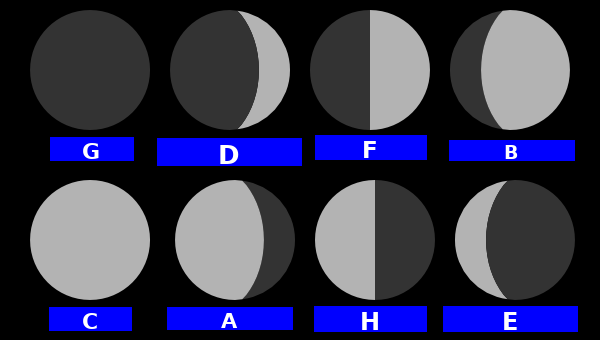}
    {Which letter marks the Waxing Crescent?}{.500}{4.5k}
  &
  \qualstripcard{quallow}{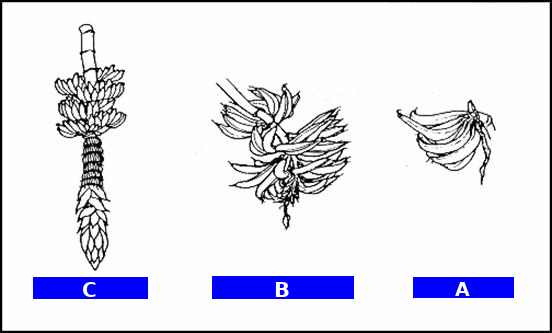}
    {Which drawing represents french plantain?}{.250}{1.1k}
  &
  \qualstripcard{quallow}{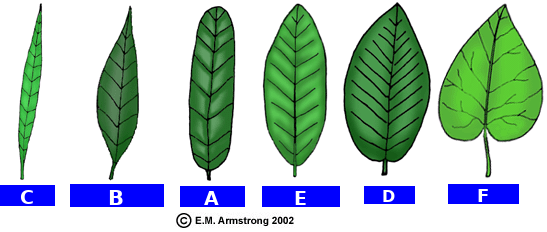}
    {A linear leaf is shown in which drawing?}{.625}{0.8k}
\end{tabular}
\endgroup
\caption{\textbf{One task category spans different solvability--demand combinations.}
Queries are from the AI2D Tables/Diagrams/Charts.
Target success rate $s_0$ uses 16 Qwen2.5-VL-3B-Instruct responses.
Demand $D$ is the median thinking-token count over three responses
from Qwen3-VL-2B-Thinking.}
\label{fig:qualitative-query-map}
\end{figure}

Figure~\ref{fig:qualitative-query-map} illustrates solvability
and demand within one AI2D category.
Both low- and high-demand examples occur above and below the
median target success rate, so the category and a broad
success-rate band do not uniquely specify demand.
Appendix~\ref{app:qualitative} shows corresponding MMK12 Geometry
examples, including two queries with identical observed
solvability but different demand.
We next test whether demand improves prediction of persistence
and generation cost beyond initial solvability.

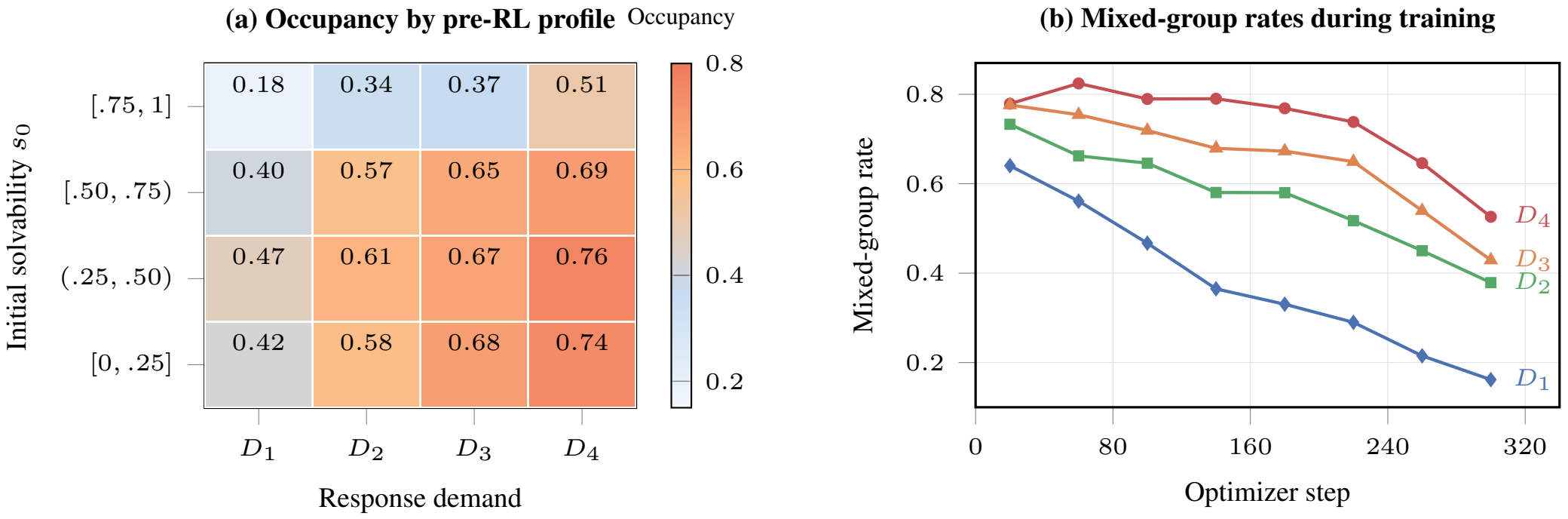
\begin{figure}[!t]
\centering

\definecolor{cD1}{HTML}{4C72B0}
\definecolor{cD2}{HTML}{55A868}
\definecolor{cD3}{HTML}{DD8452}
\definecolor{cD4}{HTML}{C44E52}

\pgfplotsset{
  qpanel/.style={
    width=\linewidth,
    height=4.6cm,
    tick align=outside,
    tick pos=left,
    label style={font=\scriptsize},
    tick label style={font=\tiny},
    title style={font=\scriptsize\bfseries, yshift=-2pt},
    axis line style={semithick},
  },
}

\begin{minipage}[t]{.48\textwidth}
\centering
\vspace{0pt}
\begin{tikzpicture}
\begin{axis}[
  qpanel,
  width=.80\linewidth,
  title={(a) Occupancy by pre-RL profile},
  colorbar,
  colorbar style={
    width=5pt,
    title={Occupancy},
    title style={font=\tiny, yshift=-1pt},
    tick label style={font=\tiny},
  },
  xmin=.5,
  xmax=4.5,
  ymin=.5,
  ymax=4.5,
  xtick={1,2,3,4},
  xticklabels={$D_1$,$D_2$,$D_3$,$D_4$},
  ytick={1,2,3,4},
  yticklabels={
    {$[0,.25]$},
    {$(.25,.50)$},
    {$[.50,.75)$},
    {$[.75,1]$}
  },
  xlabel={Response demand},
  ylabel={Initial solvability $s_0$},
  enlargelimits=false,
  point meta min=.15,
  point meta max=.80,
  colormap={lifetime}{
    rgb255(0cm)=(242,247,252);
    rgb255(1cm)=(198,219,239);
    rgb255(2cm)=(253,190,133);
    rgb255(3cm)=(239,120,90)
  },
]
\addplot[
  matrix plot*,
  mesh/cols=4,
  point meta=explicit,
  draw=white,
  line width=.5pt,
  nodes near coords={
    \pgfmathprintnumber[
      fixed,
      precision=2,
      zerofill
    ]{\pgfplotspointmeta}
  },
  every node near coord/.append style={
    font=\tiny,
    text=black
  },
]
table[meta=m] {
x y m
1 1 .420
2 1 .580
3 1 .679
4 1 .737
1 2 .473
2 2 .614
3 2 .666
4 2 .759
1 3 .398
2 3 .571
3 3 .646
4 3 .688
1 4 .184
2 4 .342
3 4 .366
4 4 .510
};
\end{axis}
\end{tikzpicture}
\end{minipage}
\hfill
\begin{minipage}[t]{.48\textwidth}
\centering
\vspace{0pt}
\begin{tikzpicture}
\begin{axis}[
  qpanel,
  title={(b) Mixed-group rates during training},
  xlabel={Optimizer step},
  ylabel={Mixed-group rate},
  xmin=0,
  xmax=340,
  ymin=.10,
  ymax=.87,
  xtick={0,80,160,240,320},
  grid=major,
  grid style={line width=.2pt, draw=gray!25},
  clip=false,
]
\addplot[
  cD4,
  thick,
  mark=*,
  mark size=1.1
]
coordinates {
  (20,.7789)
  (60,.8243)
  (100,.7895)
  (140,.7900)
  (180,.7686)
  (220,.7381)
  (260,.6459)
  (300,.5260)
};
\node[anchor=west, font=\tiny, cD4]
  at (axis cs:305,.5260) {$D_4$};

\addplot[
  cD3,
  thick,
  mark=triangle*,
  mark size=1.3
]
coordinates {
  (20,.7760)
  (60,.7543)
  (100,.7190)
  (140,.6791)
  (180,.6729)
  (220,.6493)
  (260,.5396)
  (300,.4291)
};
\node[anchor=west, font=\tiny, cD3]
  at (axis cs:305,.4291) {$D_3$};

\addplot[
  cD2,
  thick,
  mark=square*,
  mark size=1.0
]
coordinates {
  (20,.7329)
  (60,.6622)
  (100,.6459)
  (140,.5803)
  (180,.5799)
  (220,.5173)
  (260,.4501)
  (300,.3787)
};
\node[anchor=west, font=\tiny, cD2]
  at (axis cs:305,.3787) {$D_2$};

\addplot[
  cD1,
  thick,
  mark=diamond*,
  mark size=1.3
]
coordinates {
  (20,.6402)
  (60,.5610)
  (100,.4670)
  (140,.3648)
  (180,.3304)
  (220,.2899)
  (260,.2150)
  (300,.1617)
};
\node[anchor=west, font=\tiny, cD1]
  at (axis cs:305,.1617) {$D_1$};
\end{axis}
\end{tikzpicture}
\end{minipage}

\caption{\textbf{Higher-demand queries produce mixed groups more often.}
Qwen2.5-VL-3B-Instruct under standard dynamic sampling, steps 1--320.
\textbf{(a)} Query-level mixed occupancy, averaged with equal weight per
query within each solvability--demand cell.
\textbf{(b)} The fraction of candidate groups that are mixed, pooled within
each demand bin and 40-step window. Points mark window midpoints.
Both panels include candidates discarded by filtering.
Demand quartiles use median probe thinking length across correct and
incorrect responses.}
\label{fig:query-map}
\end{figure}

\section{Persistent Eligibility Shapes Training Allocation}
\label{sec:hidden-curriculum}
In this section, we test whether response demand predicts persistence, then examine
how dynamic sampling turns differences in filter acceptance into unequal
shares of training updates, creating a \emph{hidden curriculum} even when
the candidate distribution stays fixed.

\subsection{Experimental Setup}
\label{sec:setting}

\noindent\textbf{Data and target models.}
Our training pools are subsets of ViRL39K
\citep{tigerlab2025virl39k}, covering chart and diagram understanding,
spatial reasoning, mathematics, geometry, and science.
Within each run, these tasks share one policy and training budget.
We study Qwen2.5-VL-3B-Instruct, Qwen3-VL-2B-Instruct,
Qwen3-VL-2B-Thinking, and MiMo-VL-SFT-7B
\citep{bai2025qwen25vl,bai2025qwen3vl,xiaomi2025mimovl}.
These targets span 2B--7B parameters across Qwen and MiMo,
including a Thinking policy that already produces extended
reasoning before our RL runs.

\noindent\textbf{Task grouping and visual dependence.}
We group chart/diagram and spatial tasks as perception-associated,
and the remaining categories as reasoning-associated.
To examine their reliance on visual input, we measure
visual-evidence sensitivity (VES), the drop in accuracy after
corrupting or mismatching the image \citep{wang2025papo}.
In a Qwen3 pilot, image corruption reduces accuracy more for
the perception-associated family, supporting this grouping.
Appendix~\ref{app:ves-grounding} reports the visual perturbation
protocols and results.

\noindent\textbf{Demand profiling.}
We profile queries before RL using fixed probe models and
decoding settings.
The Qwen2.5 demand profile uses Qwen3-VL-2B-Thinking with
three rollouts per query.
The Qwen3 and MiMo analyses share a Qwen3-VL-4B-Thinking
reference profile with eight rollouts per query,
reusing the same measurement across target model families.
Both probes use a 16K response cap.
Demand scores remain fixed throughout target-policy training,
providing a pre-RL reference against which we track changes
in query outcomes.

\noindent\textbf{RL training.}
We train with GRPO, generating five rollouts per candidate query,
and compare DAPO-style dynamic sampling \citep{yu2025dapo}
with no-filter training.
The Qwen3 and MiMo runs use sequence-mean loss aggregation,
while the primary Qwen2.5 trajectory uses token-mean aggregation.
MiMo training uses LoRA.
Optimization rewards combine correctness with a format term,
while filtering and eligibility analyses use binary correctness.
Generation cost counts response tokens from all training candidates,
including discarded groups and refill generations.
It excludes tokens generated for profiling and evaluation.
Experimental details are provided in Appendix~\ref{app:setup}.

 \subsection{Response Demand Predicts Persistent Eligibility}
\label{sec:demand-lifetime}

Queries with higher response demand tend to remain mixed for longer.
Figure~\ref{fig:query-map}(a) shows that mean query-level mixed
occupancy increases with demand within every initial-solvability band.
Figure~\ref{fig:query-map}(b) shows mixed-group rates in 40-step
windows: in the final Qwen2.5 window, $16.2\%$ of generated groups
are mixed for $D_1$, compared with $52.6\%$ for $D_4$.
Low-demand queries also reach repeatedly observed all-correct
outcomes more often.
Appendix~\ref{app:saturation-time} defines this criterion and
reports the additional checks.

Higher-demand queries also produce mixed groups more often
without dynamic sampling.
In Qwen2.5 and Qwen3-Thinking, this association remains after
accounting for initial solvability, query composition, and
how often each query was sampled. We also check whether high-demand queries remain mixed more often
simply because their longer responses are truncated or fail to parse.
In Qwen3, the mixed-group rate gap remains after excluding
parse-failed and capped rollouts. These completion failures alone therefore do not explain the pattern.
Appendix~\ref{app:failure-sources} reports the checks.

Response demand improves prediction of persistence using only
measurements collected before RL.
Under standard dynamic sampling, adding demand to initial
solvability raises cross-validated $R^2$ for mixed occupancy
from $.134$ to $.297$ in Qwen2.5.
It also improves prediction in Qwen3-Thinking.
Appendix~\ref{app:probe} reports the full prediction results,
including comparisons with the target's own response length
and other pre-RL measurements.

\begin{figure}[!t]
\centering
\definecolor{eligblue}{HTML}{4C72B0}
\begin{tikzpicture}[
  x=\linewidth,
  y=1cm,
  every node/.style={font=\footnotesize,align=center},
  box/.style={
    draw=black!65,
    rounded corners=2pt,
    text width=.12\linewidth,
    minimum height=10mm,
    inner sep=2pt
  },
  selected/.style={box,draw=eligblue,fill=eligblue!5,thick},
  arrow/.style={-{Latex[length=2mm]},thick}
]
\node[box] (candidate) at (0,0)
  {Sample query\\$q\sim\mu_t$};

\node[box] (rollouts) at (.17,0)
  {Rollout outcomes\\$1\;1\;0\;1\;0$};

\node[selected] (gate) at (.34,0)
  {Mixed group?\\$0<c<G$};

\node[selected] (keep) at (.51,0)
  {Add to batch\\$q\sim\mu_t^{\mathrm{eff}}$};

\node[box] (full) at (.68,0)
  {Batch full?\\$B_t$ groups};

\node[selected] (update) at (.85,0)
  {Update\\policy};

\draw[arrow] (candidate) -- (rollouts);
\draw[arrow] (rollouts) -- (gate);
\draw[arrow] (gate) -- node[above,font=\scriptsize]{Yes} (keep);
\draw[arrow] (keep) -- (full);
\draw[arrow] (full) -- node[above,font=\scriptsize]{Yes} (update);

\coordinate (refill) at ([yshift=-9mm]gate.south);
\draw[thick] (gate.south) --
  node[midway,right=2pt,font=\scriptsize,inner sep=1pt]{No: discard}
  (refill);
\draw[thick] (full.south) --
  node[midway,right=2pt,font=\scriptsize,inner sep=1pt]{No}
  (full.south |- refill);
\draw[arrow]
  (full.south |- refill) --
  node[midway,below,font=\scriptsize]{Refill: sample more queries}
  (candidate.south |- refill) --
  (candidate.south);
\fill[black!65] (refill) circle[radius=1pt];
\end{tikzpicture}
\caption{\textbf{Dynamic sampling reweights the query distribution.}
Only groups with $0<c<G$ correct responses enter the update batch.
Sampling continues until $B_t$ groups are accepted, then the policy is
updated. Binary outcomes are illustrative.}
\label{fig:overview}
\end{figure}
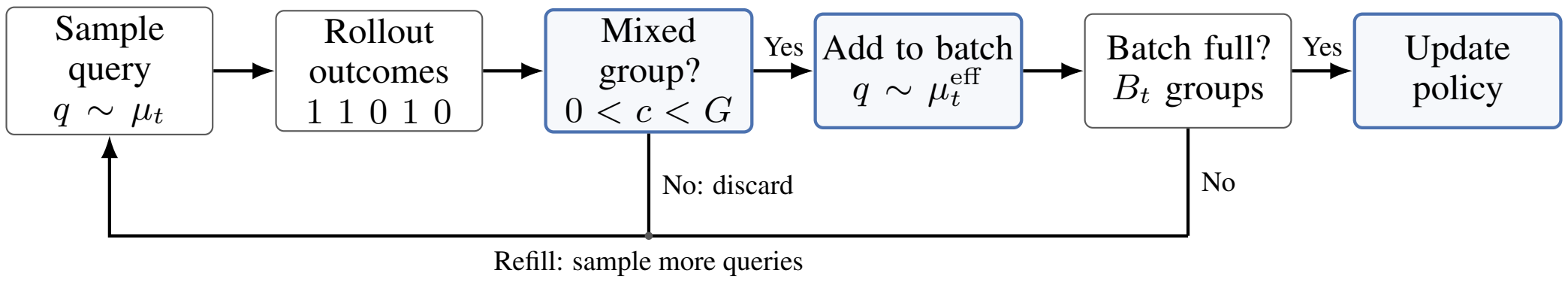

\subsection{From Persistent Eligibility to Accepted Exposure}
\label{sec:exposure-drift}

\noindent\textbf{Mechanism.}
In no-filter training, all-correct and all-incorrect groups remain in the
update batch, although their correctness-based advantages are zero.
Dynamic sampling discards these groups and generates additional candidates
to fill the batch with mixed groups.
Higher-demand queries produce mixed groups more often in our experiments,
so they occupy a larger share of the update batch under dynamic sampling,
even with uniform candidate sampling.

Figure~\ref{fig:overview} illustrates this process.
Let $\mu_t(q)$ be the probability of sampling query $q$ before filtering.
We write $\mu_t^{\mathrm{eff}}(q)$ for the expected fraction of accepted
groups that come from $q$. It describes the query distribution received
by the optimizer after filtering.
A query is sampled and retained with probability
$\mu_t(q)A_G(p_t(q))$, where $A_G(p_t(q))$ is its probability of
producing a mixed group.
For independent candidate draws with the policy and sampling distribution
fixed within a batch, normalizing these products gives the distribution
of accepted queries:
\begin{equation}
\mu_t^{\mathrm{eff}}(q)
=\frac{\mu_t(q)A_G(p_t(q))}
{\mathbb{E}_{q'\sim\mu_t}[A_G(p_t(q'))]}.
\label{eq:effective-measure}
\end{equation}
The denominator is the average filter-pass probability, assumed positive.
Thus, equal sampling probabilities need not lead to equal shares of the
update batch.
Refill continues drawing candidates from $\mu_t$ until $B_t$ groups are
accepted, so query $q$ contributes $B_t\mu_t^{\mathrm{eff}}(q)$ groups
in expectation.
Over training, these counts accumulate according to how each query's
filter-pass probability evolves. This creates a \emph{hidden curriculum}
even when the candidate sampling distribution stays fixed.

\noindent\textbf{Empirical results.}
Higher-demand queries pass the filter more often and receive a larger share
of the update batch across all four targets in Table~\ref{tab:demand-drift}.
Each demand bin supplies approximately $25\%$ of candidate groups.
Under Qwen3-Instruct, however, $D_1$ contributes only $13.1\%$ of groups
used for updates, while $D_4$ contributes $36.3\%$.
Appendix~\ref{app:change-measure} further shows that past filter-pass rates
help explain the observed shift from candidate shares to accepted shares.

These query-level differences also affect allocation across task families.
Reasoning-associated queries produce mixed groups more often than
perception-associated queries under Qwen2.5, whereas the ordering
reverses under both Qwen3 targets.
Which task family continues to supply mixed groups therefore
depends on the target setting.
Appendix~\ref{app:task-controls} reports the comparisons,
including a check on shared queries without filtering that
preserves the Qwen2.5/Qwen3-Thinking reversal.

\begin{table}[!t]
\centering\small
\caption{\textbf{Higher-demand groups receive more optimizer exposure.}
Standard dynamic sampling with all-rollout demand quartiles.
Mixed rate is the percentage of candidate groups that are mixed within each
quartile. Optimizer share is the percentage of all groups used for updates
that come from each quartile, after truncating surplus mixed groups.
Windows: Qwen2.5, steps 1--320;
both Qwen3 targets, steps 1--120; MiMo, steps 1--100.}
\label{tab:demand-drift}
\setlength{\tabcolsep}{5pt}
\renewcommand{\arraystretch}{1.08}
\begin{tabular*}{\linewidth}{@{\extracolsep{\fill}}lclrrrr@{}}
\toprule
Target & Params & Measure (\%) & $D_1$ & $D_2$ & $D_3$ & $D_4$ \\
\midrule
Qwen2.5-VL-Instruct & 3B & Mixed rate & 35.8 & 55.1 & 63.4 & 71.6 \\
 & & Optimizer share & 15.6 & 24.4 & 28.1 & 31.9 \\
\addlinespace
Qwen3-VL-Instruct & 2B & Mixed rate & 19.0 & 32.2 & 41.9 & 52.4 \\
 & & Optimizer share & 13.1 & 21.9 & 28.7 & 36.3 \\
\addlinespace
Qwen3-VL-Thinking & 2B & Mixed rate & 20.1 & 28.5 & 37.3 & 52.1 \\
 & & Optimizer share & 14.5 & 20.8 & 26.8 & 37.8 \\
\addlinespace
MiMo-VL-SFT & 7B & Mixed rate & 49.8 & 53.4 & 60.9 & 68.5 \\
 & & Optimizer share & 20.7 & 23.7 & 26.0 & 29.7 \\
\bottomrule
\end{tabular*}
\end{table}

\section{Gradient Eligibility Is Not Learning Utility}
\label{sec:eligibility-utility}
\label{sec:theory-utility}

Queries that remain mixed receive more training, but do those updates
lead to greater learning gains?
We compare low- and high-demand pools under two conditions:
the same number of accepted groups and comparable generation-token
budgets.
We measure learning utility through the improvement in held-out
performance over the starting checkpoint.

\subsection{Utility at the Same Update Budget}
\label{sec:utility-design}
\label{sec:utility-fixed-updates}

\noindent\textbf{Models and training.}
Our main interventions use Qwen3-VL-2B-Thinking with standard
dynamic sampling.
Training starts from either the base policy (early) or its
standard-training step-40 checkpoint (late).
At each starting point, we construct separate 80-query $D_1$
and $D_4$ pools matched on fine category, answer format,
and observed solvability.
Early pairs match observed correct counts exactly;
late pairs allow a small difference under a fresh profile.
We train three seeds per arm.
Appendix~\ref{app:utility-full} gives the matching procedure
and seed-level results.

Each arm receives 1,280 accepted groups over 20 optimizer steps.
Evaluation uses a disjoint 400-query panel, with 16 responses
per query and a fixed 16K response cap.
Generation cost includes responses from all candidates,
including groups discarded during filtering and refill.
This fixes the number of groups used for updates while
allowing generation cost to differ.

\noindent\textbf{Acceptance, generation cost, and held-out gains.}
High-demand pools pass the filter more often, making it easier
to fill the update batch.
Low-demand pools require more candidate generation, especially
in the early intervention as mixed groups become less frequent.
Yet their shorter responses keep training cheaper.
Despite requiring fewer candidate groups, high-demand training
uses $1.68\times$ as many generated response tokens as low-demand
training in the early intervention and $2.12\times$ in the late
intervention.
Table~\ref{tab:revision-utility-fixed} reports acceptance,
generation cost, and held-out performance.

Starting from the base policy, both pools improve held-out
performance, with low-demand training gaining $2.17$ percentage
points more at pass@$1$.
All six paired-seed pass@$1$ comparisons across the early and
late interventions favor low-demand training, with greater
variation in the size of the late difference.
In the early intervention, both a higher rate of parseable answers
and higher correctness among those answers contribute to the
low-demand advantage.
Appendix~\ref{app:utility-reliability} reports this decomposition.
The early intervention therefore provides a setting in which
less persistent queries deliver greater held-out gains with
fewer generated tokens.
Greater acceptance alone does not establish greater learning utility.

\begin{table}[!t]
\centering
\small
\caption{\textbf{Acceptance, generation cost, and learning utility.}
Qwen3-Thinking. Each arm trains on 80 queries for 20 steps,
using 1,280 accepted groups.
Early and late use separate pools matched at the base and
step-40 checkpoints, respectively.
Acceptance is the percentage of generated candidate groups used
for updates over the full intervention.
Held-out scores are three-seed means under fixed-16K evaluation.
Differences reported in the text use unrounded values.}
\label{tab:revision-utility-fixed}
\setlength{\tabcolsep}{5pt}
\renewcommand{\arraystretch}{1.08}
\begin{tabular}{@{}lrrrrr@{}}
\toprule
Policy / pool
& \shortstack[r]{Acceptance\\(\%)}
& \shortstack[r]{Gen. tokens\\(M)}
& \shortstack[r]{pass@1\\(\%)}
& \shortstack[r]{pass@8\\(\%)}
& \shortstack[r]{pass@16\\(\%)} \\
\midrule
\multicolumn{6}{l}{\emph{Early: training from the base policy}} \\
Base    & --   & --   & 51.92 & 81.79 & 85.75 \\
$D_1$   & 22.4 & 49.8 & 63.92 & 85.15 & 88.58 \\
$D_4$   & 59.7 & 83.7 & 61.74 & 84.27 & 87.17 \\
\midrule
\multicolumn{6}{l}{\emph{Late: training from step 40}} \\
Step 40 & --   & --   & 62.70 & 83.01 & 86.75 \\
$D_1$   & 69.1 & 27.5 & 63.32 & 84.21 & 87.17 \\
$D_4$   & 81.6 & 58.4 & 62.07 & 83.12 & 86.33 \\
\bottomrule
\end{tabular}
\end{table}

\noindent\textbf{Additional matched pools and MathVista evaluation.}
We extend the comparison to 141-pair and 200-pair pools
constructed from the base policy, using one seed per arm.
The former compares $D_1$ with $D_4$ over 20 updates;
the latter compares $D_1+D_2$ with $D_4$ over 40 updates.
For these added Qwen comparisons, we use Adaptive evaluation.
Whenever a response reaches the initial 16K cap, we replace
the query's entire group with 16 fresh responses at 32K.
Appendix~\ref{app:revision-evaluation} details this protocol.

Low-demand training uses fewer generated tokens in both
comparisons and achieves slightly higher pass@$1$ under
Adaptive evaluation.
Under fixed-16K evaluation, the 141-pair comparison favors
high-demand training, while the 200-pair comparison still
favors low-demand training.
In both comparisons, more held-out queries trigger 32K
reevaluation under the low-demand-trained policy.
Higher demand in the training pool therefore does not necessarily
lead to more truncation during evaluation.
These experiments extend the cost advantage to larger pools
and longer training, with smaller performance differences
than in the main early intervention.
Appendix~\ref{app:revision-utility} describes the pools,
and Table~\ref{tab:revision-utility-pools} reports both evaluations.

The early intervention shows the same ordering on MathVista
testmini.
Evaluating all 1,000 queries with one sampled response per query
at a fixed 16K cap, low-demand training achieves higher accuracy
in all three training seeds.
Appendix~\ref{app:mathvista} reports the protocol and results.

\subsection{Utility at Comparable Generation Budgets}
\label{sec:utility-generation-budget}
\label{sec:utility-extensions}
\label{sec:utility-reliability}

Can the tokens saved through shorter rollouts support useful
additional training?
We compare low-demand training for more steps with high-demand
training for fewer steps, counting all generated response tokens.

For the 200-query Qwen pools, we continue low-demand training
until it first reaches the high-demand arm's step-20 generation
budget.
This occurs at step 30, so the checkpoint is selected by cost.
The comparison uses one training seed.
At these nearby budgets, low-demand training achieves
$2.31$ percentage points higher overall pass@$1$ under Adaptive
evaluation, with gains on both perception and reasoning queries.
Table~\ref{tab:revision-utility-budget} reports the generation
costs and scores for each arm.
The overall advantage also holds under fixed-16K evaluation,
as reported in Appendix~\ref{app:revision-utility}.

We make the same comparison on MiMo-VL-SFT-7B using LoRA
and matched low- and high-demand pools of 346 queries each.
Across two training seeds, low-demand step 40 uses slightly
more generation tokens than high-demand step 20 while
receiving twice as many updates.
Evaluation uses a separate 400-query panel balanced between
perception and reasoning, with 16 responses per query at a
fixed 8K cap.
Low-demand training achieves higher perception pass@$1$
in both seeds.
The overall mean also favors low-demand training, while
reasoning scores are slightly higher under high-demand training.
This provides a non-Qwen example in which the additional
low-demand updates benefit perception tasks at comparable
generation cost.
Appendix~\ref{app:mimo-utility} gives the detailed comparison.

\begin{table}[!t]
\centering
\small
\caption{\textbf{Learning utility at comparable generation budgets.}
Qwen3-VL-2B-Thinking uses 200 queries per arm and one training seed;
MiMo-VL-SFT-7B uses 346 and two seeds.
MiMo costs and scores are two-seed means.
Qwen uses Adaptive (16K+32K) evaluation: if any response hits the
16K cap, the full group is replaced with fresh responses at 32K.
Each target has its own 400-query panel: 88 perception and 312 reasoning
queries for Qwen, and 200 of each for MiMo.
}
\label{tab:revision-utility-budget}
\setlength{\tabcolsep}{4pt}
\renewcommand{\arraystretch}{1.1}
\begin{tabular*}{\linewidth}{@{\extracolsep{\fill}}llrrrrr@{}}
\toprule
Target / evaluation & Pool & Step & \shortstack{Gen. tokens\\(M)}
& \multicolumn{3}{c}{pass@1 (\%)} \\
\cmidrule(l){5-7}
& & & & Overall & Perception & Reasoning \\
\midrule
Qwen / 16K+32K
& $D_1+D_2$ & 30 & 80.77 & 67.78 & 60.94 & 69.71 \\
& $D_4$     & 20 & 79.09 & 65.47 & 56.04 & 68.13 \\
\midrule
MiMo / Fixed 8K
& $D_1+D_2$ & 40 & 12.75 & 76.90 & 78.31 & 75.48 \\
& $D_4$     & 20 & 12.24 & 76.41 & 76.73 & 76.09 \\
\bottomrule
\end{tabular*}
\end{table}


Response demand also helps predict generation expenditure.
In Qwen3-Instruct, adding pre-RL demand to an initial-solvability
baseline raises cross-validated $R^2$ for cumulative generated
tokens per query, measured on a log scale, from $.063$ to $.313$.
Appendix~\ref{app:probe} reports the cost-prediction results.
These comparisons show that cheaper rollouts can support
additional updates that improve held-out performance.
We next ask how to control the accepted allocation when
queries with different demand levels are trained together.

\section{Controlling Which Queries Reach the Optimizer}
\label{sec:measure-control}

Unequal acceptance changes the allocation received by the optimizer.
We test whether past observations can correct this shift while retaining
the mixed-group filter. The target allocation is specified in advance;
the controller implements that target without estimating its learning utility.

\subsection{Rebalancing the Accepted Mixture}
\label{sec:inverse-acceptance}

To obtain a chosen accepted mixture, we adjust how often each demand bin
is proposed. Suppose bin $b$ has proposal weight $w_b$ and passes the filter
with probability $\bar A_b>0$.
Its accepted mass is proportional to $w_b\bar A_b$.
For desired accepted shares $\rho_b$, the ideal correction is
\begin{equation}
\rho_b^{\mathrm{acc}}=
\frac{w_b\bar A_b}{\sum_j w_j\bar A_j},
\qquad
w_b\propto\frac{\rho_b}{\bar A_b}.
\label{eq:inverse-acceptance}
\end{equation}
We use equal shares across demand quartiles as a diagnostic target.
Drift is the total-variation distance from this target, and drift reduction
is measured relative to standard dynamic sampling.
Uniform shares are not assumed to maximize utility.

The past-only controller estimates acceptance with an exponential moving
average (EMA) of earlier attempted and accepted groups.
It updates proposal weights without task labels or future outcomes.
Acceptance floors and proposal caps stabilize the correction;
implementation details appear in Appendix~\ref{app:controller-full}.
A static oracle instead uses acceptance rates from a completed standard run.
We retain this retrospective calibration as a supporting reference in
Appendix~\ref{app:revision-original-interventions}.

\subsection{Allocation Control Across Seeds and Models}
\label{sec:controller-results}

EMA reduces allocation drift in all three Qwen3-VL-2B-Thinking
training seeds.
Each comparison branches at step 40 and trains for 40 further
updates, with 2,560 accepted groups per arm.
Mean accepted shares shift from $13.6\%$ to $19.9\%$ for $D_1$
and from $39.7\%$ to $29.5\%$ for $D_4$.
Drift falls by $55.3$--$62.0\%$, while training-generation token
ratios range from $.901$ to $.998$ relative to the corresponding
standard run.
Table~\ref{tab:revision-controller} reports the allocation,
generation cost, and performance.
These costs cover the branch window, including rejected candidates,
and exclude the shared prefix and demand profiling.
The result establishes allocation control at comparable or lower
training-generation cost.

Alongside reducing allocation drift, EMA achieves higher
observed pass@$8$ and pass@$16$ in every training seed
under Adaptive evaluation.
Mean pass@$1$ also favors EMA.
The 95\% intervals across training seeds include zero
for all three performance differences.
Adaptive evaluation replaces the entire response group
with 16 fresh responses at 32K whenever any original
16K response fails to parse.
The pass@$1$ comparison depends on the evaluation protocol.
Appendix~\ref{app:revision-controller} reports the seed-level
results and both evaluations.

\noindent\textbf{Extension to MiMo.}
A single-seed MiMo-VL-SFT-7B experiment tests allocation control
in another model family.
Over steps 41--100, both arms receive 1,920 accepted groups.
Relative to the standard arm with the sampler reset at branching,
EMA reduces drift by $90.5\%$ and generated tokens by $7.0\%$,
while observed overall pass@$1$ changes little.
Table~\ref{tab:revision-controller-mimo} reports the results,
and Appendix~\ref{app:revision-controller} gives the branch
and evaluation protocols.

Together, these experiments demonstrate reproducible control
over accepted exposure across training seeds and model families.
This provides a practical way to test alternative allocation
targets and measure the learning gains they produce.

\begin{table}[!t]
\centering
\small
\caption{\textbf{EMA reduces allocation drift at comparable generation cost.}
Qwen3-VL-2B-Thinking, three-seed means.
Accepted shares and pass@$k$ are percentages.
Allocation and cost cover steps 41--80, with 2,560 accepted groups per arm;
performance is evaluated at step 80 using Adaptive evaluation.
The target assigns 25\% to each demand quartile.
Drift removed and generation-token ratios are computed relative to each
seed's Standard arm, then averaged. 
}
\label{tab:revision-controller}
\setlength{\tabcolsep}{3pt}
\renewcommand{\arraystretch}{1.1}
\begin{tabular*}{\linewidth}{@{\extracolsep{\fill}}lrrrrrrrrr@{}}
\toprule
Sampling & $D_1$ & $D_2$ & $D_3$ & $D_4$
& Drift removed & Gen. tokens & pass@1 & pass@8 & pass@16 \\
\midrule
Standard & 13.6 & 20.4 & 26.3 & 39.7
& -- & $1.000\times$ & 67.58 & 85.22 & 87.17 \\
EMA & 19.9 & 23.5 & 27.1 & 29.5
& 59.1\% & $0.956\times$ & 68.08 & 85.97 & 88.50 \\
\bottomrule
\end{tabular*}
\end{table}

\section{Related Work}
\label{sec:related-work}

\paragraph{Reinforcement learning for vision--language models.}
RL has been used to improve both visual understanding and reasoning
in VLMs
\citep{shen2025vlmr1,zhan2025visionr1,glm2025vlthinking,
kimiteam2026k25,lgai2026exaone45}.
To handle heterogeneous tasks, training recipes adapt rewards
and verifiers to different task requirements
\citep{xiaomi2025mimovl,ma2025vtriune,sarch2026vero}.
Other approaches provide more targeted feedback for visual
perception \citep{wang2025papo,miao2026seeing} or intermediate
reasoning steps \citep{zhang2025r1vl}.
Task balance is also addressed through advantage normalization
and response-length shaping \citep{hu2026openvlthinker},
optimized data mixtures \citep{modomodo2025},
and replay with adaptive objective weighting \citep{phan-etal-2026-beyond}.
We examine how a chosen data mixture translates into actual
training updates.
Even when the mixture stays fixed, filtering can change which
queries contribute to learning and how the shared budget is
distributed across tasks.

\paragraph{Dynamic sampling and rollout efficiency.}
In group-relative RL, generating a response group can incur
cost without providing a relative reward signal.
DAPO's dynamic sampling discards groups with no variation in
correctness and continues sampling until enough mixed groups
have been collected \citep{yu2025dapo}.
GRESO uses past reward dynamics to predict and skip likely
zero-variance prompts before generating their responses
\citep{zheng2025greso}.
RL-ZVP changes advantage construction to extract learning signals
from zero-variance groups \citep{rlzvp2025}.
We follow these filtering decisions over training to understand
how updates accumulate on queries that keep producing mixed groups.
Our controller uses past acceptance rates to bring this distribution
closer to a chosen target without changing the filter.

\paragraph{Curriculum learning and data selection.}
Curriculum learning organizes training by difficulty, learner
competence, or learning progress
\citep{bengio2009curriculum,platanios2019competence,graves2017automated}.
In RL, selection can use estimated learning potential
\citep{jiang2021plr} or predicted difficulty
\citep{qu2025mopps,pcl2025}.
LILO prioritizes queries with high reward variance
\citep{foster2025lilo}, while online difficulty filtering
selects queries based on the policy's current success rates
\citep{bae2025odf}.
Other approaches train domains in successive stages
\citep{wang2025nemotroncascade}.
We complement success-rate-based difficulty with response demand,
which helps predict persistence and generation cost among queries
with similar initial success rates.
Matched interventions then test whether longer persistence yields
greater held-out gains at the same update budget. Our inverse-acceptance controller realizes a chosen allocation
after filtering, so it can complement methods that determine
which queries to prioritize.

\section{Conclusion and Outlook}
\label{sec:conclusion}

Binary outcome feedback makes GRPO-style learning selective even before
explicit filtering: only mixed rollout groups provide relative advantages
through the outcome channel.
Dynamic sampling turns this local eligibility into an allocation rule
by replacing zero-variance groups, allowing queries that remain mixed
to absorb more optimizer slots.
Across Qwen2.5 and Qwen3, pre-RL solvability and response demand predict
which queries persist and the exposure and generation cost they accumulate.
Yet two matched three-seed interventions show that more persistent pools
do not provide greater held-out gains under equal accepted-update budgets.
At comparable generation budgets, cheaper rollouts support additional
updates that improve pass@$1$ in Qwen and on MiMo perception tasks.
Across three Qwen training seeds and a separate MiMo experiment,
past-only inverse-acceptance sampling reduces exposure drift
at comparable or lower generation cost, without changing
the mixed-group filter.
The central distinction is therefore among gradient availability,
optimizer allocation, and learning utility.
A nominal candidate mixture does not fully describe the effective
training distribution: accepted exposure, generation cost,
and held-out outcomes must be measured separately.
Response demand is useful as a pre-RL prior over persistence and cost,
not as a score of training utility.

\paragraph{Limitations and future work.}
Our experiments span Qwen and MiMo-VL targets with 2B--7B parameters,
including Instruct and Thinking policies.
Their scope remains controlled ViRL39K mixtures and primarily
binary correctness feedback.
The main three-seed utility interventions use one matched pool pair
per policy state, so their seed intervals do not capture
pool-construction uncertainty.
Additional Qwen pool comparisons use one seed per arm,
while the MiMo utility experiments use two.
We do not measure how selection-induced imbalance interacts with
task-gradient conflict; separating them would require holding
accepted exposure fixed.
Finally, inverse acceptance realizes a specified allocation
but does not determine its optimal target.
A concrete next step is to replenish low-demand queries as
their supply of mixed groups declines, and test whether this
yields greater held-out improvement per generated token than
repeatedly sampling the remaining eligible queries.
More broadly, response demand could help determine when to
change the training pool or its allocation, together with
online progress, completion reliability, and measured
learning gains.
\subsection*{AI Use Statement}
Generative AI tools were used to assist with manuscript organization, language
editing, and analysis-code development. The authors reviewed AI-assisted text,
verified reported claims against experiment artifacts, and checked generated
or modified analysis code against reconstructed trainer metrics where
applicable. The authors take responsibility for the final content, claims, and
artifacts.

\subsection*{Reproducibility Statement}
Appendix~\ref{app:setup} documents the model, data, reward, optimization, and
evaluation configurations. Appendices~\ref{app:utility-full} and
\ref{app:controller-full} provide seed-level intervention results and
controller details, while Appendix~\ref{app:provenance} records split, probe,
and evaluation provenance. Together, these sections specify the training,
matching, allocation, and evaluation procedures used for the reported results.

\bibliography{references}
\bibliographystyle{iclr2027_conference}

\appendix
\clearpage
\section{Experimental Setup and Measurement Provenance}
\label{app:setup}
\label{app:revision-protocols}

This appendix collects the training settings, data and probe provenance,
evaluation protocols, and cost definitions for the Qwen and MiMo experiments.
The following appendices report qualitative examples, persistence analyses,
utility interventions, and allocation control.

\subsection{Targets, Training, and Controlled Splits}
The primary trajectories use Qwen2.5-VL-3B-Instruct on 2,000 ViRL39K queries
and Qwen3-VL-2B-Thinking on 6,000 queries. The Qwen3-VL-2B-Instruct bridge run
uses the same 6,000 queries and training configuration as Qwen3-Thinking.
Table~\ref{tab:app-config} summarizes the settings that differ across targets.

The Qwen2.5 split was constructed from the high and low extremes of the original
visual-evidence-sensitivity profile. Its two 1,000-query halves were matched on
design-time solvability, fine category, answer schema, and MCQ status. Each
half contains 173 perception-associated and 827 reasoning-associated queries.
The Qwen3 split contains two 3,000-query design halves with the same category
and answer-schema composition; each contains 796 perception-associated and
2,204 reasoning-associated queries. The perception shares are $.173$ and $.265$, respectively. We use
within-target comparisons for the main analyses and the shared-query check
in Appendix~\ref{app:task-controls} to compare targets on common data.

\begin{table}[!t]
\centering\small
\caption{\textbf{Primary training configurations.}
Steps denote each analysis window; budgets differ across settings.}
\label{tab:app-config}
\begin{tabular}{lrrrrl}
\toprule
Target & Queries & Horizon & $G$ & Steps & Aggregation \\
\midrule
Qwen2.5-VL-3B-Instruct & 2,000 & 2,048 & 5 & 320 & token mean \\
Qwen3-VL-2B-Thinking & 6,000 & 16,384 & 5 & 120 & sequence mean \\
Qwen3-VL-2B-Instruct & 6,000 & 16,384 & 5 & 120 & sequence mean \\
\bottomrule
\end{tabular}
\end{table}

These Qwen arms use a global accepted-group batch size of 64, no KL penalty,
and AdamW with \texttt{bf16} arithmetic, learning rate $10^{-6}$,
$\beta=(0.9,0.999)$, weight decay $.01$, no warmup, and asymmetric clipping
$(\varepsilon_{\mathrm{low}},\varepsilon_{\mathrm{high}})=(.2,.3)$. The
filter key is binary accuracy and retains groups with mean accuracy strictly
between $.01$ and $.99$, which for $G=5$ is exactly $0<c<G$; it refills until
64 accepted groups are obtained. Rollouts use
temperature $1.0$ and top-$p=.95$; Qwen3 additionally uses top-$k=20$.

Table~\ref{tab:revision-setting} summarizes the trajectory and allocation
pools across targets. Utility experiments use separate matched pools.

\begin{table}[!t]
\centering\small
\caption{\textbf{Targets and pools for trajectory and allocation analyses.}
P: chart/diagram and spatial tasks; R: other categories.
Caps are training response-token limits. Utility experiments use separate
matched pools; both Qwen3 targets share one candidate pool.}
\label{tab:revision-setting}
\setlength{\tabcolsep}{4pt}
\begin{tabular}{lrrrl}
\toprule
Target & Queries & P / R & Response cap & Main role \\
\midrule
Qwen2.5-VL-3B-Instruct & 2,000 & 346 / 1,654 & 2,048 & Trajectories \\
Qwen3-VL-2B-Thinking & 6,000 & 1,592 / 4,408 & 16,384 & Trajectories, control \\
Qwen3-VL-2B-Instruct & 6,000 & 1,592 / 4,408 & 16,384 & Target comparison \\
MiMo-VL-SFT-7B & 1,064 & 502 / 562 & 8,192 & Persistence, control \\
\bottomrule
\end{tabular}
\end{table}

The MiMo-VL-SFT-7B persistence and controller pool contains 1,064 queries,
with 266 in each demand quartile. For training efficiency, we exclude
queries answered correctly in all eight base-policy profiling responses.
The resulting pool has 502 perception and 562 reasoning queries.
It balances demand-bin counts, while retaining variation in initial solvability.
Demand comes from the shared Qwen3-VL-4B-Thinking profile.

MiMo controller training uses five rollouts per query, an 8,192-token
response cap, and 32 accepted groups per update. The comparison covers
steps 41--100. MiMo utility uses 346 queries per arm and 64 accepted groups
per update, with the same group size and training response cap.
Utility LoRA adapts attention projections; controller LoRA also adapts
MLP projections.

\subsection{Reward, Filtering, and Outcome Measurement}

The rule-based verifier extracts the final answer and normalizes
multiple-choice labels against their option values. Training advantages use
the format-augmented score
$0.9\,\text{accuracy}+0.1\,\text{format}$, but the filter key, every
eligibility state, and every filtering statistic in this paper use binary
accuracy: all-fail has $c=0$, all-pass has $c=G$, and mixed has $0<c<G$.
Within each rollout group, scalar rewards are centered and divided by the
group sample standard deviation plus $\epsilon=10^{-6}$; no additional
cross-group advantage normalization is applied.

For a query with $c$ correct answers among $n$ rollouts, we estimate
\[
\widehat{\mathrm{pass}@k}
=1-\frac{\binom{n-c}{k}}{\binom{n}{k}},
\]
and average this quantity across queries. End-policy pass@$k$ therefore uses
binary correctness rather than the format-inclusive training reward.
Accepted exposure counts groups actually used for optimizer updates.
When the final refill round produces surplus mixed groups, only those
included in the update batch count toward accepted exposure. Parse failures and cap hits
are reported separately in the reliability decomposition.

The observational trajectories and Qwen2.5 pilot use one training run
per arm. The early and late Qwen3 utility interventions and the main Qwen3
controller study each use three training seeds. Additional Qwen utility
pools use one seed, MiMo utility uses two, and MiMo control uses one.
The separate step-100 Qwen3 calibration also uses one run per arm.

\subsection{Data, Panel, and Probe Provenance}
\label{app:provenance}

Response demand is the median thinking-token count across all rollouts from a
fixed probe VLM distinct from the target policy. Qwen2.5 analyses use
Qwen3-VL-2B-Thinking with $n=3$;
Qwen3 analyses and utility-pool construction use Qwen3-VL-4B-Thinking with
$n=8$. The MiMo experiments reuse this Qwen3-VL-4B-Thinking profile. Unless otherwise stated, primary observational analyses use all-rollout
demand.
Both probes use temperature $1.0$, top-$p=.95$, top-$k=20$, and a
16,384-token response horizon; demand is therefore defined relative to this
fixed decoding setup.

Initial solvability is measured with the target policy. The Qwen2.5 and
Qwen3-Thinking controlled trajectory regressions and the early/late Qwen3
utility matching use 16-rollout profiles. Qwen3-Instruct and MiMo use
eight-rollout profiles. The Qwen3-Thinking predictor ladder in
Appendix~\ref{app:probe} instead uses the stored three-rollout initial
success rate and target-self length. The three-rollout score also appears
in the original full-split construction summaries.
The Qwen2.5 and Qwen3 training splits share 399 exact query identities;
these form the paired target comparison in Appendix~\ref{app:task-controls}.

Evaluation panels are query-disjoint from their corresponding training sets.
The Qwen2.5 400-query panel contains 454 image references, ten of which also
appear in the 2,000-query training set (2.2\%); all compared Qwen2.5 arms share
this condition. The early and late Qwen3 utility endpoints use the same 400
queries, 16 rollouts per query, and one common evaluation seed, so paired query
intervals condition on that evaluation draw. The single-run step-100 Qwen3 calibration and Qwen2.5 matched pilot
use 32 rollouts per query. The main three-seed Qwen3 controller uses 16,
with Adaptive evaluation defined in Appendix~\ref{app:revision-evaluation}. We report training-seed variation
separately from query-bootstrap uncertainty whenever multiple training seeds
exist.

\subsection{Evaluation Protocols and Confidence Intervals}
\label{app:revision-evaluation}

The early and late 80-query Qwen utility interventions use a fixed
16,384-token response cap. The larger Qwen utility comparisons and the
three-seed Qwen controller study report Adaptive evaluation in the main
text. Fixed-16K comparisons appear with the utility and controller
results in Appendices~\ref{app:revision-utility}
and~\ref{app:revision-controller}.

Adaptive evaluation first generates 16 responses per query at a 16K cap.
For the larger utility comparisons, any response reaching that cap
triggers 16 fresh responses at a 32,768-token cap for the entire query.
For the controller comparison, the trigger is any parsing failure.
The replacement rule applies separately to each evaluated policy and
replaces the whole response group regardless of whether its score improves.
Unselected queries retain their initial groups.
This protocol was introduced after inspecting the initial evaluations.
It changes both the generation horizon and the sampled responses, so the
comparison with fixed 16K measures their combined effect.

MiMo uses 16 responses per query with a fixed 8,192-token cap.
MathVista uses one sampled response per query at a fixed 16K cap,
as described in Appendix~\ref{app:mathvista}.

For the three-seed Qwen utility, controller, and MathVista comparisons,
we compute 95\% $t$ intervals over seed-paired differences, with two
degrees of freedom. Pass@$k$ is first calculated within each seed and
then averaged across seeds. The main controller's drift reduction and
generation-token ratios are likewise calculated within seed, then averaged.

The additional equal-update Qwen pool table reports point estimates.
The Qwen near-budget intervals use paired-query bootstrap resampling
for its single trained-policy pair. MiMo near-budget intervals use
5,000 family-stratified paired-query resamples after averaging each
query's outcomes across the two training seeds.
These query intervals measure variation across evaluation queries for
the trained policies, while the seed intervals measure variation across
training runs. All reported differences use unrounded scores.

\subsection{Generation and Profiling Costs}
\label{app:revision-costs}

Training-generation cost counts response tokens from all candidates,
including discarded groups and refill. Logged training-step times,
where reported, include rollout and optimization.
Generation-token matching leaves input processing, backward computation,
profiling, and evaluation outside the matched quantity.

The shared 6,000-query demand profile uses eight responses per query from
Qwen3-VL-4B-Thinking, totaling 177.68M recorded response tokens.
We report this measurement cost separately from target-policy training
and reuse the profile across Qwen and MiMo experiments.
Token counts from the 4B probe and 2B target describe separate cost
components; they are not equivalent compute units.

\subsection{Role and Replication of Each Training Arm}
\label{app:evidence-map}

The training arms serve different evidential roles; a single arm denotes one
training trajectory, not one evaluation rollout.

\noindent\textbf{Persistence and prediction.}
The Qwen2.5 and Qwen3-Thinking standard and no-filter trajectories are single
runs used to analyze persistence, exposure drift, saturation, and task
projection. The single Qwen3-Instruct bridge trajectory tests whether the
Qwen3 task ordering is specific to Thinking mode and supplies target-self
length controls.

\noindent\textbf{Utility interventions.}
The early and late Qwen3-Thinking D1/D4 interventions branch from the base and
step-40 policies, respectively, and each use three training seeds per arm.
Together they provide the primary finite-budget utility contrast across two
policy states; the early intervention additionally stress-tests rapid signal
depletion. The Qwen2.5 no-filter pilot and staging arms provide single-run
cross-setting evidence about utility and presentation order.

\noindent\textbf{Allocation control.}
The main Qwen3 Standard--EMA comparison uses three training seeds at step 80.
MiMo provides a separate single-seed comparison at step 100. A single-run
Qwen3 Standard/Oracle/EMA calibration at step 100 supplies the implementation
and retrospective-oracle reference in
Appendix~\ref{app:revision-original-interventions}.

\section{Qualitative Examples and Task Grounding}
\label{app:qualitative-grounding}

\subsection{Qualitative-Map Selection and Full Prompts}
\label{app:qualitative}

\begin{figure*}[!t]
\centering
\begingroup
\definecolor{qualhigh}{HTML}{B24C3D}
\definecolor{quallow}{HTML}{3D6FA3}
\ifdefined\qualappcardwidth\else\newlength{\qualappcardwidth}\fi
\setlength{\qualappcardwidth}{0.40\textwidth}
\ifdefined\qualapprowheight\else\newlength{\qualapprowheight}\fi
\ifdefined\qualapphighheight\else\newlength{\qualapphighheight}\fi
\ifdefined\qualapplowheight\else\newlength{\qualapplowheight}\fi
\setlength{\fboxsep}{3pt}
\setlength{\fboxrule}{0.8pt}
\ifdefined\qualappRHL\else\newsavebox{\qualappRHL}\fi
\ifdefined\qualappRHH\else\newsavebox{\qualappRHH}\fi
\ifdefined\qualappRLL\else\newsavebox{\qualappRLL}\fi
\ifdefined\qualappRLH\else\newsavebox{\qualappRLH}\fi

\newcommand{\qualapplabel}[3]{%
  \parbox[b][\dimexpr#3+2\fboxsep+2\fboxrule\relax][c]{11pt}{%
    \centering\rotatebox[origin=c]{90}{%
      \textcolor{#1}{\small\bfseries #2}%
    }%
  }%
}

\newcommand{\qualappprepare}[5]{%
  \sbox{#1}{%
    \begin{minipage}[b]{\dimexpr\qualappcardwidth-2\fboxsep-2\fboxrule\relax}
      \centering
      \parbox[c][27mm][c]{\linewidth}{%
        \centering
        \includegraphics[width=\linewidth,height=26mm,keepaspectratio]{#2}%
      }\par
      {\color{black!25}\rule{\linewidth}{0.35pt}}\par
      {\raggedright\small #3\par}
      \smallskip
      {\raggedright\small\color{black!72}%
       $s_0=#4$\; $D=#5$\par}
    \end{minipage}%
  }%
}

\newcommand{\qualappmeasure}[1]{%
  \ifdim\dimexpr\ht#1+\dp#1\relax>\qualapprowheight
    \setlength{\qualapprowheight}{\dimexpr\ht#1+\dp#1\relax}%
  \fi
}

\newcommand{\qualappcard}[3]{%
  \fcolorbox{#1}{white}{%
    \parbox[b][#2][t]{\dimexpr\qualappcardwidth-2\fboxsep-2\fboxrule\relax}{%
      \usebox{#3}%
    }%
  }%
}

\qualappprepare{\qualappRHL}{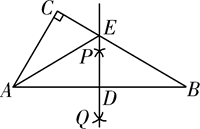}
  {In right $\triangle ABC$, $\angle A=60^\circ$.
   The perpendicular bisector of $AB$ meets $BC$ at $E$.
   If $CE=4$, find $AE$.}
  {.188}{6.8k}
\qualappprepare{\qualappRHH}{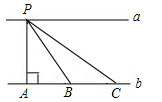}
  {Given $a\parallel b$, $P\in a$, $A,B,C\in b$, and $PA\perp b$,
   with $PA=2$, $PB=3$, and $PC=4\,\mathrm{cm}$,
   find the distance between $a$ and $b$.}
  {.562}{3.6k}
\qualappprepare{\qualappRLL}{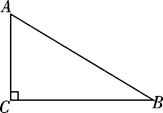}
  {Right $\triangle ABC$ has $\angle C=90^\circ$, $\angle B=37^\circ$,
   and $BC=32$. Using $\tan 37^\circ\approx0.75$, find $AC$.}
  {.188}{1.2k}
\qualappprepare{\qualappRLH}{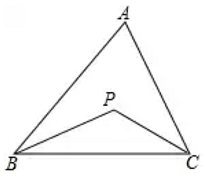}
  {In $\triangle ABC$, $BP$ and $CP$ bisect $\angle B$ and $\angle C$.
   If $\angle A=70^\circ$, find $\angle BPC$.}
  {.562}{1.2k}

\setlength{\qualapprowheight}{0pt}
\qualappmeasure{\qualappRHL}\qualappmeasure{\qualappRHH}
\setlength{\qualapphighheight}{\qualapprowheight}
\setlength{\qualapprowheight}{0pt}
\qualappmeasure{\qualappRLL}\qualappmeasure{\qualappRLH}
\setlength{\qualapplowheight}{\qualapprowheight}

\setlength{\tabcolsep}{3pt}
\renewcommand{\arraystretch}{1.0}
\begin{tabular}{@{}c cc@{}}
  & \multicolumn{2}{c}{\textbf{MMK12 $\cdot$ Geometry}} \\[2pt]
  & \small\bfseries Low initial solvability
  & \small\bfseries High initial solvability \\[1pt]

  \qualapplabel{qualhigh}{High response demand}{\qualapphighheight}
  & \qualappcard{qualhigh}{\qualapphighheight}{\qualappRHL}
  & \qualappcard{qualhigh}{\qualapphighheight}{\qualappRHH}
  \\[4pt]

  \qualapplabel{quallow}{Low response demand}{\qualapplowheight}
  & \qualappcard{quallow}{\qualapplowheight}{\qualappRLL}
  & \qualappcard{quallow}{\qualapplowheight}{\qualappRLH}
\end{tabular}
\endgroup
\caption{\textbf{Distinct query profiles within MMK12 Geometry.}
Examples use the same thresholds and selection protocol as
Figure~\ref{fig:qualitative-query-map}; full prompts appear in
Appendix~\ref{app:qualitative}.}
\label{fig:app-reasoning-query-map}
\end{figure*}

The examples in Figure~\ref{fig:qualitative-query-map} and
Figure~\ref{fig:app-reasoning-query-map} follow the same deterministic
selection protocol. The medians of the full Qwen2.5 split define the axes:
$s_0=.375$ from 16 fresh target rollouts per query and $D=2{,}207$ thinking
tokens from the probe. The main-text figure fixes AI2D
Tables/Diagrams/Charts; the appendix figure fixes MMK12 Geometry.
Candidates must have exactly one locally available image. Within each
quadrant, we select the query nearest its medoid in $(s_0,\log D)$ space.
Training outcomes are not used, and no examples are manually substituted.

\paragraph{Full reasoning prompts.}
Figure~\ref{fig:app-reasoning-query-map} uses compact, complete summaries so
that all four cards remain legible. The longer original prompts are reproduced
below, with only the image placeholder removed and mathematical typography
normalized.
\begin{enumerate}
  \item \textbf{High demand, low initial solvability.}
  In the figure, in $\triangle ABC$, $\angle C=90^\circ$ and
  $\angle CAB=60^\circ$. Follow these steps to construct: (1) with $A$ and
  $B$ as centers, and a radius greater than $\frac{1}{2}AB$, draw arcs that
  intersect at points $P$ and $Q$; (2) draw line $PQ$, intersecting $AB$ at
  point $D$ and $BC$ at point $E$, and connect $AE$. If $CE=4$, then find $AE$.

  \item \textbf{High demand, high initial solvability.}
  As shown in the figure, $a\parallel b$, point $P$ is on line $a$, and
  points $A$, $B$, and $C$ are on line $b$. $PA\perp AC$, and
  $PA=2\,\mathrm{cm}$, $PB=3\,\mathrm{cm}$, and $PC=4\,\mathrm{cm}$.
  The distance between lines $a$ and $b$ is
  \underline{\hspace{1em}}\,$\mathrm{cm}$.

  \item \textbf{Low demand, low initial solvability.}
  In the right triangle $ABC$, $\angle C=90^\circ$, $\angle B=37^\circ$,
  and $BC=32$. Find $AC$. (Reference data:
  $\sin 37^\circ\approx0.60$, $\cos 37^\circ\approx0.80$, and
  $\tan 37^\circ\approx0.75$.)

  \item \textbf{Low demand, high initial solvability.}
  In the figure, in $\triangle ABC$, $BP$ and $CP$ bisect $\angle ABC$ and
  $\angle ACB$, respectively, and $\angle A=70^\circ$. Then $\angle P=\underline{\hspace{1cm}}^\circ$.
\end{enumerate}

\subsection{Visual-Evidence Sensitivity and Task Grounding}
\label{app:ves-grounding}

Appendix~\ref{app:task-controls} uses a deliberately coarse grouping of
perception- and reasoning-associated categories. We validate that grouping
with visual-evidence sensitivity (VES), rather than defining it by category
names alone. Following the clean-versus-corrupted visual comparison of
\citet{wang2025papo}, we define an accuracy-based VES as the drop from clean
to corrupted-image accuracy; adjusted analyses residualize this drop against
an independently measured clean accuracy. The Qwen3-VL-2B pilot uses
PAPO-style random patch corruption, whereas the Qwen2.5 profile replaces the
image with one from another query in the same fine category. VES therefore
measures reliance on the correct image, while response demand measures the
deliberation elicited in the response.

The Qwen3 entries in both panels of Table~\ref{tab:app-ves-grounding} come
from the same 250-query pilot. Panel (a) uses the 248 queries assigned to the
two task families. Panel (b) retains the five categories with at least 15
Qwen3 examples and compares their adjusted means with the Qwen2.5 2,000-query
profile.

\begin{table*}[!t]
\centering
\caption{\textbf{Visual dependence across probes.}
\textbf{(a)} Clean-minus-corrupted accuracy under Qwen3 patch noise.
\textbf{(b)} Residualized category-level VES under Qwen3 patch noise and
Qwen2.5 within-category image mismatch.}
\label{tab:app-ves-grounding}
\begin{minipage}[t]{.43\textwidth}
\centering
\small
\textbf{(a) Task-family contrast}\\[2pt]
\setlength{\tabcolsep}{3pt}
\begin{tabular}{lrrrr}
\toprule
Group & $n$ & Clean & Perturbed & VES \\
\midrule
Perception & 71 & .5023 & .1596 & \textbf{.3427} \\
Reasoning & 177 & .5254 & .4218 & .1036 \\
\bottomrule
\end{tabular}
\end{minipage}
\hfill
\begin{minipage}[t]{.54\textwidth}
\centering
\small
\textbf{(b) Category-level transfer}\\[2pt]
\setlength{\tabcolsep}{4pt}
\begin{tabular}{lrrc}
\toprule
Category & Qwen3 & Qwen2.5 & Rank \\
\midrule
Tables/Diagrams/Charts & $+.1982$ & $+.0981$ & 1 / 2 \\
Spatial Reasoning & $+.1454$ & $+.1110$ & 2 / 1 \\
Non-geometric Math & $-.0234$ & $-.0083$ & 3 / 3 \\
Geometric Reasoning & $-.1508$ & $-.0414$ & 4 / 4 \\
Science & $-.1661$ & $-.0487$ & 5 / 5 \\
\bottomrule
\end{tabular}
\end{minipage}
\end{table*}

In panel (a), the family-level VES difference is $+.2391$ (bootstrap 95\%
interval $[+.1368,+.3323]$) and grows to $+.2589$ after clean-accuracy
adjustment. In panel (b), the rank correlation across the five sufficiently
represented categories is $+.900$ and the value correlation is $+.975$.
Because the Qwen3 profile is a small pilot with three rollouts per condition,
these results support category-level grounding rather than a reliable
query-level Qwen3 VES measure.

The Qwen2.5 split was originally stratified using an earlier VES profile, but
fresh target profiling reveals a solvability difference of $-.0678$ between
its high- and low-VES halves (95\% interval $[-.0907,-.0449]$). Adding this
fresh solvability estimate reduces the high-VES coefficient for all-pass
occupancy from $+.1115$ $[+.062,+.161]$ to $+.0352$
$[-.012,+.082]$. Re-matching on the fresh VES profile likewise gives an
all-pass contrast of $-.006$ $[-.050,+.037]$. These checks motivate
using the fresh solvability profile in the persistence analyses. VES supplies
the visual-dependence comparison, while response demand supplies the
persistence predictor.

The two measurements are also empirically distinct before RL. On a separate
600-query profile with repeated corruptions, adding VES to a model of log
response demand changes held-out $R^2$ only from $.3290$ to $.3292$
(partial $R^2=.0003$). VES and response demand therefore serve different roles here: visual
dependence grounds the task grouping, while demand characterizes response
generation and subsequent eligibility.
\section{Robustness of Persistence and Exposure}
\label{app:persistence-robustness}

\subsection{When Does Probe-Derived Demand Add Information?}
\label{app:probe}

\noindent\textbf{Measurements and baselines.}
The target responses used to estimate initial solvability also provide
a response-length measurement. We compare probe-derived demand with this
target-self length and other pre-RL measurements to identify when an
external profile adds predictive information.

The Qwen2.5 analysis uses Qwen3-VL-2B-Thinking with three rollouts per query;
the Qwen3 analyses use Qwen3-VL-4B-Thinking with eight. Response demand
$D_{\mathrm{all}}$ is the median thinking-token length over all probe
rollouts.

\noindent\textbf{Primary persistence specification.}
The controlled occupancy analyses supporting Section~\ref{sec:demand-lifetime} use
query-level mixed occupancy as the outcome, exact $s_0$ fixed effects, and
controls for fine category, answer schema, and presentation count, with HC3
intervals. Qwen2.5 uses steps 1--320; the Qwen3 standard and no-filter
regressions use windows through steps 100 and 160, respectively.
For the reported predictive increments, repeated $5\times5$-fold
cross-validation compares a baseline containing $s_0$, source, category,
answer schema, MCQ status, and presentation count with the same model plus log
response demand. Because presentation count is realized during training, these controlled
occupancy analyses are retrospective. Table~\ref{tab:app-predictor-ladder}
separately evaluates predictor sets composed only of measurements available
before RL.

\noindent\textbf{Predictor-ladder comparisons.}
Target-self length is the median full-response token count from target-policy
profiling: eight rollouts per query for Qwen2.5-Instruct and Qwen3-Instruct,
and three for Qwen3-Thinking. The Qwen2.5 and Qwen3-Thinking comparisons
average six repeated five-fold splits; the Qwen3-Instruct analysis averages
eight. The Qwen3-Thinking ladder uses the stored three-rollout initial success
rate and standard-run trajectory through step 122. Nested comparisons within a target use identical queries and folds;
Each comparison measures the increment from adding demand within the
same target, feature setup, and set of held-out queries.

\begin{table}[!t]
\centering\small
\caption{\textbf{Incremental persistence prediction across targets.}
Repeated held-out $R^2$ for mixed occupancy.
Rich profile: $s_0$, probe accuracy, reward variance, disagreement,
and truncation. The last row adds demand after target-self length.
Qwen3-Thinking uses its three-rollout initial success rate;
increments are computed before rounding.}
\label{tab:app-predictor-ladder}
\setlength{\tabcolsep}{2.5pt}
\begin{tabular}{lrrr}
\toprule
Predictors & \multicolumn{2}{c}{Qwen2.5-Instruct} & Qwen3-Thinking \\
\cmidrule(lr){2-3}\cmidrule(l){4-4}
 & No filter & Standard & Standard \\
\midrule
\multicolumn{4}{l}{\emph{Compact profiles}} \\
Initial solvability $s_0$ & .1103 & .1343 & .0128 \\
Response demand & .1865 & .2356 & .1147 \\
$s_0$ + response demand & .2381 & .2972 & .1251 \\
\addlinespace
\multicolumn{4}{l}{\emph{Stringent incremental test}} \\
Rich pre-RL profile & .1240 & .1518 & .2002 \\
\quad + target-self length & .1766 & .2329 & .2475 \\
\quad + response demand & \textbf{.2491} & \textbf{.3199} & \textbf{.2517} \\
\quad $\Delta$ from response demand & \textbf{+.0725} & \textbf{+.0870} & \textbf{+.0043} \\
\bottomrule
\end{tabular}
\end{table}

\noindent\textbf{Target-dependent predictive value.}
For Qwen2.5, adding response demand after the full target-self-length baseline
raises $R^2$ by $.0725$ without filtering and $.0870$ under standard
filtering. The target has a 2,048-token response horizon, whereas the probe
can express longer deliberation. The gain may therefore partly reflect
compression of the target-self length signal. This is a possible
explanation for the observed predictive increment.

For Qwen3-Thinking, adding demand to initial solvability raises $R^2$
from $.0128$ to $.1251$. With target-self length and the other probe
statistics already included, the increment is $.0043$. Thus the additional
information depends on which pre-RL measurements are already available.

For Qwen3-Instruct, probe demand adds $.0086$ to mixed-occupancy $R^2$
beyond initial solvability and $.0077$ after target-self length is included.
Target-self length alone adds $.0009$ beyond solvability. Their rank
correlation is $.515$.

\noindent\textbf{Predicting cumulative generation cost.}
We also predict $\log(1+T_q)$, where $T_q$ counts all response tokens
generated for a query during training, including discarded groups.
On the 6,000-query Qwen3-Instruct pool, the baseline uses $s_0$ and $s_0^2$.
Adding probe demand raises held-out $R^2$ from $.0630$ to $.3133$.
The target's pre-RL response length gives $.7157$ with solvability,
and adding probe demand to that model gives $.7254$.
These comparisons use five folds and eight repeated splits.
The external profile therefore provides a pre-RL estimate of future
generation expenditure; target-self length is also informative when available.

\noindent\textbf{Late-stream persistence and generation cost.}
In Qwen3-Instruct, the demand-conditioned curriculum strengthens after step
60. The $D_4{:}D_1$ accepted-exposure ratio rises from $2.38$ over steps
1--60 to $3.23$ over steps 61--120; in the final 20 steps, $D_4$ supplies
$.399$ of accepted groups and $D_1$ only $.099$. Meanwhile, candidate
acceptance falls from $.395$ to $.325$, candidate groups per optimizer step
rise from 162 to 197, and generated tokens per accepted group rise from
$29.5$K to $44.4$K ($+50.7\%$). Parse failure, cap hits, and format success
remain stable as generation cost and response length increase. Only about $12\%$ of the accepted-response length
increase is explained by the shift toward higher-demand quartiles; the
remainder occurs within quartiles. These are training-stream diagnostics, not
held-out utility measurements.

\noindent\textbf{Probe robustness.}
Some Qwen2.5 sampling arms were originally constructed with
$D_{\mathrm{succ}}$, the median over correct probe rollouts, rather than
$D_{\mathrm{all}}$. The two log-demand definitions correlate at $.985$,
assign 91.5\% of queries to the same quartile, and change held-out $R^2$ by at
most $.003$. We use $D_{\mathrm{all}}$ in Table~\ref{tab:app-predictor-ladder}
and retain the original bins only when evaluating an arm constructed from
them.

Persistence prediction also transfers across probe families. On the 399 queries
shared by the Qwen2.5 and Qwen3-Thinking splits, one GLM-4.1V-9B profile adds
positive held-out signal for both targets, although the Qwen-family probe is
stronger. This supports reusing a fixed profile across targets while choosing
which measurements to collect according to their incremental value.

\noindent\textbf{Interpretation of the intervention.}
The D1/D4 interventions compare pools selected by probe-derived demand. Because
those pools can also differ in target-self response length, they estimate the
finite-budget utility of the resulting allocations; they do not identify a
causal effect of response demand or response length itself.

\subsection{Demand and Persistence in MiMo}
\label{app:revision-mimo-persistence}

On the 1,064-query MiMo pool through step 100, a one-standard-deviation
increase in $\log(1+D)$ is associated with $4.33$ percentage points
higher mixed occupancy, with a 95\% HC3 interval of $[2.45,6.22]$.
The regression adjusts for initial observed correct count, category,
answer format, and log attempted-group count.
Because the last variable is observed during training, this is a
retrospective association.
Adding source, pool origin, and target-self response length gives
$2.23$ pp $[-0.22,+4.69]$.
The basic association extends the demand--persistence pattern beyond
Qwen; the expanded adjustment shows its overlap with the target's own
response length and dataset composition.

\subsection{Demand and the Time to Repeated All-Pass Outcomes}
\label{app:saturation-time}

Mixed occupancy averages repeated states but does not directly record when a
query leaves the eligible region. We therefore define an event time on the
Qwen2.5 trajectories. A query reaches \emph{stable all-pass} at the first
candidate exposure for which at least three of the next four observed groups
are all-pass. Queries that never satisfy this criterion are right-censored;
stable all-fail is tracked separately rather than counted as continued
learning. Measuring time in query-level candidate exposures permits comparison
despite the greater refill volume under filtering.

\begin{table}[!t]
\centering\small
\caption{\textbf{High-demand queries reach stable all-pass later and less often.}
Median exposure is conditional on reaching the event;
quartiles use $D_{\mathrm{all}}$.}
\label{tab:app-saturation-time}
\setlength{\tabcolsep}{4pt}
\begin{tabular}{lrrrrr}
\toprule
 & \multicolumn{3}{c}{Standard filtering} & \multicolumn{2}{c}{No filter} \\
\cmidrule(lr){2-4}\cmidrule(l){5-6}
Quartile & Stable pass & Median exposure & Stable fail & Stable pass & Median exposure \\
\midrule
$D_1$ & .862 & 3 & .044 & .700 & 1 \\
$D_2$ & .700 & 6 & .056 & .456 & 2 \\
$D_3$ & .554 & 9 & .116 & .314 & 3 \\
$D_4$ & .386 & 14 & .170 & .134 & 4 \\
\bottomrule
\end{tabular}
\end{table}

The standard and no-filter traces contain medians of 23 and 10 candidate
exposures per query, respectively. Event rates should therefore be compared
across demand quartiles within an arm, not interpreted as a causal filtering
effect between arms.

The ordering survives without filtering and within the first 160 steps, where
degeneration is negligible. Across these specifications, a one-unit increase
in log demand has a Cox log-hazard coefficient between approximately $-.40$
and $-.57$: higher demand is associated with a lower rate of reaching stable
all-pass. Adding demand after target-self length raises event-time concordance
from $.7212$ to $.7644$ without filtering and from $.6960$ to $.7321$ under
standard filtering. These results complement mixed occupancy with an event-time view of
repeated success. Stable all-fail remains a separate observed outcome.

\subsection{Persistence Need Not Mean Progress}
\label{app:taxonomy}

We analyze 5,948 transitions from 3,199 queries that are mixed at their current
Qwen3 observation. For each transition, we record whether the next observed
group remains mixed and the change in empirical solve probability. We
residualize both outcomes within current solve probability, training window,
answer schema, and pre-RL correct-count strata, then aggregate repeated
observations with empirical-Bayes shrinkage.

The signs of residual persistence and progress define four descriptive
regions: greater persistence and progress, greater persistence alone,
greater progress alone, and lower values of both. These labels summarize
observed trajectories. From $D_1$ to $D_4$, the persistence-only region
rises from $14.9\%$ to $31.2\%$, while the progress-only region falls
from $63.3\%$ to $32.7\%$. The region with both greater persistence and
progress changes little, from $15.8\%$ to $17.2\%$.

An exact-matched audit additionally controls category, prior accepted exposure,
and current truncation. Relative to $D_1$, $D_4$ has higher next-observation
mixedness ($+.156$, clustered 95\% interval $[+.129,+.190]$) and more
subsequent included groups ($+.0625$, $[+.0474,+.0808]$), but lower solve-rate
progress ($-.0649$, $[-.0779,-.0496]$). This audit is observational because
exposure and re-observation remain policy-dependent; the matched interventions
in Appendix~\ref{app:utility-full} supply the allocation contrast.

\subsection{Failure Sources and Group-Size Robustness}
\label{app:failure-sources}

We test whether high-demand groups remain mixed merely because long outputs
are truncated or fail to parse, and whether the demand ordering depends on the
rollout group size used by the eligibility rule.

For each Qwen3 candidate group, we remove every parse-failed or cap-hit rollout
and recompute whether the remaining outcomes contain both a correct and a
parsed, uncapped incorrect answer. This \emph{parsed-clean mixedness} is a
sensitivity analysis, not the filter used in training. Both rates use all
complete candidate groups as the denominator; a cleaned group with fewer than
two remaining rollouts is counted as non-mixed. Counts are pooled within query
for Qwen3-Instruct and within matched pair for the utility pulses. For both
pulses, the three training seeds are summed within pair before paired cluster
bootstrapping.

\begin{table}[!t]
\centering\small
\caption{\textbf{Mixedness after excluding reliability failures.}
Entries are candidate-group mixed-rate contrasts.}
\label{tab:app-failure-sources}
\begin{tabular}{lccc}
\toprule
Sample & Original $D_4-D_1$ & Parsed-clean $D_4-D_1$ & Gap retained \\
\midrule
Q3-Instruct, steps 1--60 & $+.3267$ & $+.3167$ & $97.0\%$ \\
Q3-Thinking, early pulse & $+.3910$ & $+.3577$ & $91.5\%$ \\
Q3-Thinking, late pulse & $+.1360$ & $+.1317$ & $96.8\%$ \\
\bottomrule
\end{tabular}
\end{table}

\noindent\textbf{The mixedness gap remains after removing completion failures.}
Cluster-bootstrap 95\% intervals for the original and parsed-clean contrasts
are, respectively, $[+.2970,+.3576]$ and $[+.2860,+.3464]$ for
Qwen3-Instruct, $[+.3258,+.4509]$ and $[+.2929,+.4179]$ for the early pulse,
and $[+.0791,+.1925]$ and $[+.0756,+.1885]$ for the late pulse. In
Qwen3-Instruct, groups whose failures are all parsed, uncapped, and incorrect
still yield a $D_4-D_1$ gap of $+.2702$ $[+.2402,+.2991]$. Reliability
involvement among $D_4$ mixed groups falls from $15.8\%$ in steps 1--10 to
$7.2\%$ in steps 41--60, while $D_4$ mixed occupancy remains high
($.632$ to $.540$).

\noindent\textbf{Late-intervention check.}
In the late intervention, training-time parse-failure and cap-hit rates are
$0.047\%$ and $0.061\%$ for $D_1$, versus $0.774\%$ and $0.901\%$ for $D_4$;
parsed-clean mixedness retains $96.8\%$ of the eligibility gap. Thus the
training-time selection difference is not primarily generated by completion
failures. Appendix~\ref{app:utility-reliability} separately decomposes the
held-out endpoint contrast. Rollout-level parsing and cap annotations for this analysis are
available for Qwen3.

The original contrasts in Table~\ref{tab:app-failure-sources} ($.3910$ early;
$.1360$ late) are candidate-group mixed-rate contrasts.
Table~\ref{tab:utility-intervention} instead reports realized accepted groups
divided by all candidates, giving rounded differences of $.373$ and $.125$.
The quantities differ because the final refill attempt at each step can
produce surplus mixed groups. The trainer concatenates accepted groups in
generation order and admits the first 64; any surplus remains in the candidate
diagnostic but not in accepted exposure.

\paragraph{Rollout group-size boundary check.}
\label{app:group-size}

For each observed $G=5$ group with $c$ correct outcomes, we compute the exact
probability that a uniformly sampled subset of size $g$ is mixed. This preserves
the realized rollouts while varying only the local eligibility calculation.

\begin{table}[!t]
\centering\small
\caption{\textbf{Exact group-size subsampling.}
Expected mixed rates; parentheses give D4/D1 acceptance ratios.}
\label{tab:app-group-size}
\begin{tabular}{lrrrr}
\toprule
Panel & $g=2$ & $g=3$ & $g=4$ & $g=5$ \\
\midrule
Qwen2.5 no-filter & .311 (1.84) & .466 (1.84) & .559 (1.81) & .621 (1.77) \\
Qwen2.5 standard & .281 (2.09) & .422 (2.09) & .507 (2.05) & .565 (2.01) \\
Qwen3 no-filter & .177 (2.40) & .266 (2.40) & .321 (2.38) & .359 (2.36) \\
Qwen3 standard & .169 (2.47) & .254 (2.47) & .307 (2.45) & .345 (2.43) \\
\bottomrule
\end{tabular}
\end{table}

Eligibility increases monotonically with $g$, as predicted by the kernel,
while the demand ordering changes little. This fixed-rollout calculation does
not simulate how a genuinely different group size would alter refill stopping,
optimizer updates, or the policy trajectory; it is a boundary check on the
local selection model.

\subsection{Task Projection and Boundary Dynamics}
\label{app:task-controls}

We define perception as Tables/Diagrams/Charts plus Spatial Reasoning and
reasoning as mathematics, geometry, science, and the remaining reasoning
categories. Table~\ref{tab:app-three-target-pr} reports mixed occupancy under
standard filtering. The adjusted column standardizes to common support over
target solvability, Qwen3-VL-4B probe demand, answer schema, MCQ status, and
source. Because source overlap is incomplete, these are common-support
descriptions rather than causal task effects.

\begin{table}[!t]
\centering\small
\caption{\textbf{Perception--reasoning eligibility depends on the target.}
Entries are perception minus reasoning mixed occupancy.}
\label{tab:app-three-target-pr}
\begin{tabular}{lrrr}
\toprule
Target and window & P mixed & R mixed & Raw / adjusted P$-$R \\
\midrule
Qwen2.5-Instruct, sequence-mean filter, 1--320 & .1227 & .2163 & $-.0936/-.1650$ \\
Qwen3-Instruct, filter, 1--60 & .4614 & .3828 & $+.0786/+.0301$ \\
Qwen3-Instruct, filter, 61--120 & .3830 & .3109 & $+.0721/+.0600$ \\
Qwen3-Thinking, filter, 1--120 & .4545 & .3039 & $+.1506/+.0862$ \\
\bottomrule
\end{tabular}
\end{table}

Qwen3-Instruct follows Qwen3-Thinking rather than Qwen2.5-Instruct in both
halves of training. The shared ordering across Qwen3 Instruct and
Thinking settings shows that it is not specific to Thinking mode. Composition explains much of the
early Qwen3-Instruct magnitude, while the adjusted late gap remains positive.
In both Qwen3 policies,
perception also receives more accepted groups per query after composition
control; reasoning can nevertheless consume more generated tokens because its
responses are longer. Query-group allocation and token compute are distinct.

Four controls narrow the reversal claim. First, Qwen3 remains positive without
filtering, so filtering exploits rather than creates the ordering. Second,
solvability and composition adjustment does not change the Qwen3 sign. Third,
on the same 399 query identities under sequence-mean, no-filter training,
Qwen2.5 has P$-$R $=-.2605$ (query-cluster 95\% interval
$[-.309,-.214]$), whereas Qwen3-Thinking has $+.1851$
$[+.080,+.289]$. Finally, moving Qwen2.5 from token to sequence mean makes its
gap more negative rather than moving it toward Qwen3. The task ordering therefore depends on the target setting. Model family,
initial capability, response horizon, and training state remain possible
contributors to this difference.

\paragraph{Observed boundary transitions.}
\label{app:boundary-dynamics}

Boundary audits distinguish repeated extreme outcomes from exits out of the
mixed state. The Qwen3-Thinking standard-filter audit over steps 1--100 reports
all-fail-to-all-fail rates of $.431$ for perception and $.638$ for reasoning.
The perception-minus-reasoning contrast is $-.174$ after standardization over
initial solvability and response-demand strata (query-cluster bootstrap
95\% interval $[-.298,-.079]$).

The Qwen3-Instruct audit concatenates the original steps 1--60 with the
successful resumed run at steps 61--120; an abandoned trace from a
checkpoint-save failure is excluded. Mixed-to-all-pass exits remain more
common for reasoning in both halves. The adjusted P$-$R contrast is $-.062$
(95\% CI $[-.114,-.011]$) over steps 1--60 and $-.050$
($[-.083,-.017]$) over steps 61--120. Both windows have the same direction; the late-by-perception
interaction does not distinguish the two contrasts. By contrast, late all-fail-to-all-fail rates are nearly identical
for perception and reasoning ($.579$ and $.577$); their adjusted difference is
$+.012$ ($[-.065,+.090]$). Windowed transition claims rely mainly on step 41
onward because few queries are re-observed earlier.

These audits describe different boundary patterns accompanying the same
higher-perception-occupancy ordering. Their observation schedules,
training windows, and adjustment specifications differ, so we do not interpret
the cross-policy contrasts as acquisition-rate estimates. In particular,
repeated all-fail observations need not represent permanent absorption.

\subsection{Filtering, Aggregation, and Training Dynamics}
\label{app:filtering-dynamics}

We compare filtering and loss aggregation to connect training-stream
selection with held-out performance. A Qwen2.5 factorial comparison holds
the 400-query, 32-rollout panel fixed while varying zero-variance filtering
and token- versus sequence-mean loss aggregation. The primary Qwen2.5
observational trajectory elsewhere in the paper uses token-mean aggregation;
the sequence-mean arms here are controlled factor arms. Table~\ref{tab:app-filter-factorial}
reports matched endpoints at steps 160 and 320. Coverage equals pass@32 on this
panel.

\begin{table}[!t]
\centering\scriptsize
\caption{\textbf{Qwen2.5 filtering comparison at matched steps.}
All entries use the same held-out panel.}
\label{tab:app-filter-factorial}
\setlength{\tabcolsep}{3.2pt}
\begin{tabular}{llrrrrrr}
\toprule
Aggregation & Filter & Step & pass@1 & pass@8 & Coverage & Parse fail & Mean length \\
\midrule
Token mean & Off & 160 & .4550 & .8054 & .8975 & .0047 & 461 \\
           &     & 320 & .4666 & .7782 & .8750 & .0688 & 403 \\
Token mean & On  & 160 & .4579 & .7975 & .8950 & .0067 & 462 \\
           &     & 320 & .4383 & .7548 & .8500 & .2015 & 528 \\
Sequence mean & Off & 160 & .4752 & .7699 & .8675 & .0016 & 345 \\
              &     & 320 & .5111 & .7155 & .7975 & .0014 & 215 \\
Sequence mean & On  & 160 & .4935 & .7414 & .8350 & .0014 & 274 \\
              &     & 320 & .5188 & .6950 & .7450 & .0006 & 178 \\
\bottomrule
\end{tabular}
\end{table}

At step 320, under sequence-mean aggregation, filtering changes pass@1 by $+.0077$
(query-paired 95\% interval $[-.015,+.030]$) but coverage by $-.0525$
($[-.088,-.018]$). Under token mean, it changes pass@1 by $-.0284$
($[-.041,-.016]$) and coverage by $-.0250$ ($[-.048,-.003]$); this arm also
develops substantial parse failure. The comparisons hold optimizer steps
fixed, while generated tokens and the supply of mixed groups can differ.
They therefore distinguish the amount of training signal admitted by refill
from the held-out gains obtained at the reported endpoints.

\paragraph{A possible filtering--aggregation interaction.}
The token-mean arms are nearly indistinguishable at step 160: filtering changes
pass@1 from $.4550$ to $.4579$ and parse failure from $.0047$ to $.0067$. The
larger difference appears only later. One plausible explanation is a feedback
between the two operations. Filtering repeatedly admits queries with persistent
outcome variation, while token-mean aggregation gives a response influence
roughly proportional to its number of valid tokens. Queries that are both
persistent and token-heavy can therefore receive greater selection frequency
and greater within-batch weight. This account is consistent with the late rise
in response length and parse failure in the token-mean filtered arm, but it is
not identified by this factorial: the coverage loss is not concentrated in
high-demand or reasoning queries, and no arm holds response length fixed. We
therefore treat the interaction as a mechanism hypothesis rather than an
explanation established by the endpoint contrast.
\section{Utility Interventions and Supporting Checks}
\label{app:utility-support}

\subsection{Matched Interventions at Two Policy States}
\label{app:utility-full}

\noindent\textbf{Design.}
The early intervention branches from the Qwen3-VL-2B-Thinking base policy;
the late intervention branches from its standard-filtering step-40
checkpoint. We construct separate pools of 80 low-demand ($D_1$) and 80
high-demand ($D_4$) queries, pair-matched on fine category, answer schema, and
current solvability from 16 fresh rollouts. The early arm means are both
$.5445$, with a $7.25\times$ response-demand ratio. Late paired solvability
differs by at most $3/16$; its arm means are $.5508$ and $.5375$, with a
$7.12\times$ demand ratio.

Each run receives 20 optimizer steps, or exactly 1,280 accepted groups, under
the same filtering and training configuration. We train three seeds per arm
and evaluate every endpoint with 16 rollouts on the same disjoint 400-query
panel. The estimand is the held-out effect of allocating the same accepted
update budget to the two matched pools from a common policy state. Each intervention arm initializes a fresh optimizer and scheduler from its
common starting policy.

For per-query accepted-group counts $e_q$, exposure effective sample size is
$\mathrm{ESS}=(\sum_q e_q)^2/\sum_q e_q^2$. It equals 80 when accepted
exposure is uniform across all queries in an arm and decreases as exposure
concentrates on fewer queries.

\begin{table}[!t]
\centering
\small
\caption{\textbf{Late-intervention endpoints by seed.}
All policies use the same 400-query evaluation panel.}
\label{tab:utility-seeds}
\begin{tabular}{lcccc}
\toprule
Arm & pass@1 & pass@4 & pass@8 & pass@16 \\
\midrule
Step-40 branch policy & .6270 & .7817 & .8301 & .8675 \\
$D_1$, seed 1 & .6322 & .7948 & .8446 & .8725 \\
$D_4$, seed 1 & .6313 & .7920 & .8382 & .8675 \\
$D_1$, seed 2 & .6366 & .7941 & .8398 & .8725 \\
$D_4$, seed 2 & .6145 & .7781 & .8270 & .8625 \\
$D_1$, seed 3 & .6308 & .7941 & .8418 & .8700 \\
$D_4$, seed 3 & .6164 & .7789 & .8286 & .8600 \\
\bottomrule
\end{tabular}
\end{table}

\noindent\textbf{Results across training seeds.}
In the late intervention, all 12 seed-paired pass@$k$ contrasts favor $D_1$.
The pass@1 differences are
$+.0009$, $+.0220$, and $+.0144$, with a mean of $+.0124$. A query bootstrap
conditional on these trained policies gives $[+.0045,+.0204]$, whereas the
95\% $t$ interval across the three training seeds is
$[-.0141,+.0390]$. The three seeds agree on the direction; the seed interval quantifies
the variation in effect size across runs.

\noindent\textbf{Generation cost.}
To obtain the same 1,280 accepted groups, $D_1$ uses 1,853 candidate groups
with acceptance $.691$, whereas $D_4$ uses 1,568 with acceptance $.816$.
Nevertheless, $D_4$ consumes 58.4M candidate and 48.6M accepted response
tokens, compared with 27.5M and 21.1M for $D_1$. Higher acceptance therefore
makes the group budget easier to fill but does not make it cheaper in tokens.

\paragraph{Early seed-level endpoints.}
\label{app:early-pulse}

\begin{table}[!t]
\centering
\small
\caption{\textbf{Early-intervention endpoints by seed.}
All policies use the same 400-query panel, with 16 rollouts per query.}
\label{tab:early-utility-seeds}
\begin{tabular}{lcccc}
\toprule
Arm & pass@1 & pass@4 & pass@8 & pass@16 \\
\midrule
Base policy & .5192 & .7486 & .8179 & .8575 \\
$D_1$, seed 1 & .6425 & .8021 & .8508 & .8800 \\
$D_4$, seed 1 & .6134 & .7824 & .8366 & .8700 \\
$D_1$, seed 2 & .6384 & .8027 & .8575 & .8950 \\
$D_4$, seed 2 & .6192 & .7908 & .8452 & .8750 \\
$D_1$, seed 3 & .6366 & .7967 & .8462 & .8825 \\
$D_4$, seed 3 & .6197 & .7945 & .8464 & .8700 \\
\bottomrule
\end{tabular}
\end{table}

Relative to the common base policy, the mean gains are
$+.1199/+.0519/+.0336/+.0283$ for $D_1$ and
$+.0982/+.0406/+.0248/+.0142$ for $D_4$ at pass@1/4/8/16. Thus both
allocations are useful at the early state, while $D_1$ produces the larger
gain at every reported $k$ under the same accepted-update budget.

The early pass@1 differences are $+.0291$, $+.0192$, and $+.0169$, with
a mean of $+.0217$ and a training-seed 95\% $t$ interval
$[+.0057,+.0378]$. Every per-seed query-bootstrap interval also excludes
zero. Early pass@16 is positive in all three seeds (mean $+.0142$;
$[+.0012,+.0271]$ across seeds). The pass@4 and pass@8 means are positive,
but their training-seed intervals include zero.

\begin{table}[!t]
\centering
\scriptsize
\caption{\textbf{Early low-demand eligibility depletes in every seed.}
Entries are $D_1/D_4$. Tokens are in millions; ESS is out of 80 queries.}
\label{tab:early-training-seeds}
\setlength{\tabcolsep}{3.5pt}
\begin{tabular}{lccccc}
\toprule
Seed & Acceptance & Candidate groups & Candidate tokens
& Accepted tokens & ESS \\
\midrule
1 & $.228/.590$ & $5{,}624/2{,}168$ & $48.7/84.1$
  & $13.9/50.2$ & $36.8/69.9$ \\
2 & $.209/.613$ & $6{,}120/2{,}088$ & $53.6/82.7$
  & $14.1/51.4$ & $36.5/72.0$ \\
3 & $.237/.588$ & $5{,}408/2{,}176$ & $47.2/84.4$
  & $14.1/50.8$ & $37.6/70.7$ \\
\bottomrule
\end{tabular}
\end{table}

On average, early $D_1$ requires $2.67\times$ as many candidate groups to
fill the same accepted-update budget. Its shorter responses still keep its
candidate-token cost lower: $D_4$ uses $1.68\times$ the candidate tokens and
$3.61\times$ the accepted tokens. The higher candidate-group requirement and lower token cost of $D_1$
appear in all three training seeds.

\begin{table}[!t]
\centering
\small
\caption{\textbf{Full accounting for the early and late utility interventions.}
Three-seed means; 1,280 accepted groups per arm, fixed 16K evaluation.
Acceptance is optimizer-used groups divided by candidates.
Token ratios are $D_4/D_1$; performance differences are $D_1-D_4$.
ESS is out of 80 training queries.}
\label{tab:utility-intervention}
\resizebox{\linewidth}{!}{%
\begin{tabular}{llccccccc}
\toprule
State & Training pool & Acceptance & Candidate tokens & Accepted tokens
& ESS & pass@1 & pass@8 & pass@16 \\
\midrule\midrule
Early & Base policy & --- & --- & --- & ---
& .5192 & .8179 & .8575 \\
& Low demand ($D_1$) & .224 & 49.8M & 14.1M & 37.0
& .6392 & .8515 & .8858 \\
& High demand ($D_4$) & .597 & 83.7M & 50.8M & 70.9
& .6174 & .8427 & .8717 \\
& Cost ratio / metric $\Delta$ & --- & $1.68\times$ & $3.61\times$ & ---
& $+.0217$ & $+.0088$ & $+.0142$ \\
\midrule
Late & Step-40 branch & --- & --- & --- & ---
& .6270 & .8301 & .8675 \\
& Low demand ($D_1$) & .691 & 27.5M & 21.1M & 72.7
& .6332 & .8421 & .8717 \\
& High demand ($D_4$) & .816 & 58.4M & 48.6M & 77.1
& .6207 & .8312 & .8633 \\
& Cost ratio / metric $\Delta$
& --- & $2.12\times$ & $2.30\times$ & ---
& $+.0124$ & $+.0108$ & $+.0083$ \\
\bottomrule
\end{tabular}}
\end{table}

\subsection{Accounting for the Endpoint Difference}
\label{app:utility-reliability}

We separate endpoint accuracy into parsing success and correctness
among parsed responses to locate the observed performance difference.

The logged format-augmented score is $1.0$ for a correct parsed answer, $0.1$
for a parsed but incorrect answer, and $0.0$ for an unparseable answer; the
binary accuracy field used for evaluation is one only in the first case.
Hence endpoint accuracy factors as $FC$, where $F$ is parseable completion
and $C$ is correctness conditional on parsing. We use the exact symmetric
decomposition
\[
\Delta(FC)=\frac{\Delta F(C_1+C_4)}{2}
           +\frac{\Delta C(F_1+F_4)}{2}.
\]
\noindent\textbf{Late intervention.}
Across the three late seeds, the mean $D_1-D_4$ pass@1 gap is $+.0124$;
$+.0125$ comes from parseable completion and approximately zero from
conditional correctness. The seed-level completion contributions are
$-.0011$, $+.0243$, and $+.0142$, while the corresponding
conditional-correctness contributions are $+.0020$, $-.0023$, and $+.0002$.
Mean conditional correctness is $.6869$ at the step-40 branch, $.6810$ after
$D_1$ training, and $.6811$ after $D_4$ training.

Mean response length, cap rate, and parse failure are 7,114, $.077$, and $.070$
for $D_1$, compared with 7,879, $.100$, and $.089$ for $D_4$. The branch values
are 7,718, $.095$, and $.087$. Thus $D_1$ shortens responses and improves
completion reliability. Conditional correctness remains close between
the endpoints, so the late $D_1/D_4$ difference is concentrated in parsing
success under the fixed 16K evaluation.

\noindent\textbf{Early intervention.}
The base policy has mean response length 6,803 and parse failure $.0522$.
The corresponding values are 6,921 and $.058$ after $D_1$ training, and 7,316
and $.071$ after $D_4$ training. Both arms therefore achieve their substantial
base-relative pass@1 gains despite slightly higher parse failure.

Across the three early seeds, the mean $D_1-D_4$ pass@1 gap is $+.0217$.
Parseable
completion contributes $+.0086$, with seed-level values $+.0134$, $+.0056$,
and $+.0068$. Correctness conditional on completion contributes $+.0131$,
with seed-level values $+.0157$, $+.0136$, and $+.0101$; its training-seed
95\% $t$ interval is $[+.0061,+.0201]$. Mean response length, cap rate, and
parse failure are 6,921, $.064$, and $.058$ for $D_1$, compared with 7,316,
$.077$, and $.071$ for $D_4$. The early contrast therefore contains a
replicated conditional-correctness component and is not solely a completion
effect.

\noindent\textbf{Evaluation strata.}
Across held-out demand quartiles from $D_1$ through $D_4$, the early mean
$D_1-D_4$ pass@1 contrasts are $+.0288$, $+.0067$, $+.0248$, and $+.0267$;
the late contrasts are $+.0021$, $+.0090$, $+.0096$, and $+.0292$.
The low-demand allocation also improves performance on high-demand
evaluation queries in these comparisons. These are descriptive subgroup
results. The early contrast is $+.0457$ on the 88 perception queries and
$+.0150$ on the 312 reasoning queries.

\noindent\textbf{Policy-state comparison.}
The early and late pass@1 differences are $+.0217$ and $+.0124$.
The early-minus-late paired-query interval is $[-.0033,+.0221]$ for the
observed trained policies. Both settings favor low-demand training in their
mean results; because the checkpoint and matched pool change together,
they are separate settings for the allocation comparison.

\subsection{Additional Qwen Pools and Generation Budgets}
\label{app:revision-utility}

Appendix~\ref{app:utility-full} describes the 80-query early and late
interventions. The larger Qwen pools start from the base policy and match
the observed correct count out of 16, fine category, and answer format
exactly within each pair. The 141-pair design compares $D_1$ with $D_4$;
the 200-pair design compares $D_1+D_2$ with $D_4$.
The latter low-demand arm contains 102 $D_1$ and 98 $D_2$ queries.

Pool selection uses seeded random edge costs with query and image
uniqueness constraints. Queries and exact image-file hashes shared with
the evaluation panel or earlier utility pools are excluded.
The two new designs share 85 low-arm and 133 high-arm queries, so they
provide overlapping pool comparisons. Profiling origin is outside the
Qwen matching criteria. Matching task composition across training arms
also allows the overall perception/reasoning proportions to differ from
the balanced MiMo design.

At equal update counts, the 141-query low/high arms use 45.53M/81.49M
generated tokens over 20 updates. The 200-query arms use 116.40M/188.52M
over 40 updates. Each update contains 64 accepted groups.
Table~\ref{tab:revision-utility-pools} reports both evaluations.

\begin{table}[!t]
\centering\small
\caption{\textbf{The cost gap persists across additional pools.}
Qwen3-Thinking from the base policy, one seed per arm, equal accepted-group
budgets. The 141-pair pools compare $D_1/D_4$; the 200-pair pools compare
$(D_1+D_2)/D_4$. Differences are Low minus High.
Evaluation protocols: Appendix~\ref{app:revision-evaluation}.}
\label{tab:revision-utility-pools}
\setlength{\tabcolsep}{4pt}
\begin{tabular}{@{}lrrrr@{}}
\toprule
Matched pairs & Groups/arm & Gen. tokens & \multicolumn{2}{c}{$\Delta$pass@1 (pp)} \\
 & & High/Low & Fixed 16K & Adaptive \\
\midrule
141 & 1,280 & $1.79$ & $-.67$ & $+.45$ \\
200 & 2,560 & $1.62$ & $+.55$ & $+.44$ \\
\bottomrule
\end{tabular}
\end{table}

For the Qwen generation-budget comparison, high-demand step 20 uses
79,087,289 tokens. Low-demand step 29 remains below this budget at
76,923,116 tokens. Step 30 is the first checkpoint to reach it, at
80,768,005 tokens, a $2.125\%$ difference.
Checkpoint selection therefore uses accumulated generation cost.
The low/high accepted-group counts are 1,920/1,280.

The Qwen utility evaluation panel contains 400 queries: 88 perception
and 312 reasoning. Overall scores retain these proportions.
Under Adaptive evaluation, the near-budget pass@$1$ difference is
$+2.31$ pp overall, $+4.90$ pp on perception, and $+1.58$ pp on reasoning.
Table~\ref{tab:revision-utility-budget-ci} reports the Adaptive scores
and query-bootstrap intervals.
Table~\ref{tab:revision-utility-budget-fixed} gives the fixed-16K check
on the same trained checkpoints.

\begin{table}[!t]
\centering
\small
\caption{\textbf{Fixed-16K evaluation of the Qwen generation-budget comparison.}
The checkpoints are the same as in Table~\ref{tab:revision-utility-budget}:
low-demand ($D_1+D_2$) step 30 and high-demand ($D_4$) step 20,
with one training seed.
Each query has 16 responses at a fixed 16K cap.
Differences are Low minus High; intervals use paired-query bootstrap
resampling and do not estimate variation across training seeds.}
\label{tab:revision-utility-budget-fixed}
\setlength{\tabcolsep}{5pt}
\renewcommand{\arraystretch}{1.1}
\begin{tabular*}{\linewidth}{@{\extracolsep{\fill}}lrrrrr@{}}
\toprule
Panel & Queries & \multicolumn{2}{c}{pass@1 (\%)}
& $\Delta$ (pp) & 95\% CI \\
\cmidrule(lr){3-4}
& & Low & High & & \\
\midrule
Overall & 400 & 64.58 & 62.42 & $+2.16$ & $[+0.78,+3.58]$ \\
Perception & 88 & 59.30 & 54.76 & $+4.55$ & $[+0.57,+8.88]$ \\
Reasoning & 312 & 66.07 & 64.58 & $+1.48$ & $[+0.12,+2.86]$ \\
\bottomrule
\end{tabular*}
\end{table}

\subsection{Matched-Pool Utility in MiMo}
\label{app:mimo-utility}

The MiMo comparison uses matched $D_1+D_2$ and $D_4$ pools of 346 queries
each, trained with LoRA across two seeds.
Utility pairs match the observed correct count out of eight, category,
answer format, profiling horizon, and pool origin.
Each arm has 172 perception and 174 reasoning queries.
The low-demand arm contains 132 $D_1$ and 214 $D_2$ queries;
the high-demand arm contains 346 $D_4$ queries.

MiMo low-demand step 40 and high-demand step 20 use
12,647,461/12,469,517 generated tokens for seed 1 and
12,843,278/12,012,755 for seed 2.
Each low-demand arm receives 2,560 accepted groups and each high-demand
arm receives 1,280. The separate held-out panel has 200 perception and
200 reasoning queries.
The two-seed mean low-minus-high pass@$1$ differences are $+0.48$ pp
overall, $+1.58$ pp on perception, and $-0.61$ pp on reasoning.
Perception gains are positive in both seeds.
Table~\ref{tab:revision-utility-budget-ci} reports the two-seed mean scores
and query-bootstrap intervals for each task family and the full panel.
These task-family comparisons describe where the observed gains occur;
they do not establish a formal task-by-allocation interaction.

\begin{table}[!t]
\centering
\small
\caption{\textbf{Uncertainty in the generation-budget utility comparisons.}
Low is $D_1+D_2$ and High is $D_4$.
Qwen compares Low step 30 with High step 20 using one training seed;
MiMo compares steps 40 and 20, averaging two seeds.
Scores are pass@$1$ percentages; differences and intervals are in
percentage points and are calculated before rounding.
The 95\% intervals use paired-query bootstrap resampling.
For MiMo, resampling is stratified by task family after averaging
query outcomes across seeds. Intervals describe variation across
evaluation queries for these trained policies.}
\label{tab:revision-utility-budget-ci}
\setlength{\tabcolsep}{5pt}
\renewcommand{\arraystretch}{1.1}
\begin{tabular*}{\linewidth}{@{\extracolsep{\fill}}lrrrrr@{}}
\toprule
Panel & Queries & Low & High & Low$-$High & 95\% CI \\
\midrule
\multicolumn{6}{@{}l}{\emph{Qwen3-VL-2B-Thinking: Adaptive 16K+32K}} \\
Overall & 400 & 67.78 & 65.47 & $+2.31$ & $[+0.95,+3.72]$ \\
Perception & 88 & 60.94 & 56.04 & $+4.90$ & $[+1.07,+9.16]$ \\
Reasoning & 312 & 69.71 & 68.13 & $+1.58$ & $[+0.22,+2.94]$ \\
\midrule
\multicolumn{6}{@{}l}{\emph{MiMo-VL-SFT-7B: Fixed 8K, two-seed means}} \\
Overall & 400 & 76.90 & 76.41 & $+0.48$ & $[-0.23,+1.24]$ \\
Perception & 200 & 78.31 & 76.73 & $+1.58$ & $[+0.50,+2.77]$ \\
Reasoning & 200 & 75.48 & 76.09 & $-0.61$ & $[-1.55,+0.36]$ \\
\bottomrule
\end{tabular*}
\end{table}

\subsection{Cross-Target Check and Staging}

\paragraph{Qwen2.5 staging and mixture order.}
\label{app:demand-staging}
The Qwen2.5 pilot uses no filtering and token-mean aggregation. Its 211-query
$D_1$ and $D_4$ pools are matched on fresh $s_0$, fine category, and MCQ
status, while their median demands differ by $14.0\times$. Three additional
arms allocate equal per-query exposure to both strata in opposite orders or
interleave them 1:1.

\begin{table}[!t]
\centering\small
\caption{\textbf{Demand-staging comparisons.}
Single-run endpoints on the same 400 queries, with 32 evaluation rollouts
per query.}
\label{tab:app-demand-staging}
\setlength{\tabcolsep}{5pt}
\begin{tabular}{lrrrrr}
\toprule
Arm & pass@1 & pass@8 & pass@16 & pass@32 & D4-eval pass@8 \\
\midrule
D1 only & .4146 & .8026 & .8701 & .9100 & .7722 \\
D4 only & .4056 & .7831 & .8466 & .8900 & .7242 \\
Joint 1:1 & .4082 & .7958 & .8623 & .9025 & .7561 \\
D1 $\rightarrow$ D4 & .4118 & .7945 & .8607 & .8975 & .7509 \\
D4 $\rightarrow$ D1 & .4020 & .7894 & .8562 & .8975 & .7491 \\
\bottomrule
\end{tabular}
\end{table}

The two sequential schedules yield results close to joint training;
their paired-query intervals relative to the joint arm include zero at
pass@1, pass@8, and pass@16. The direct $D_1$-only minus $D_4$-only contrast is
$+.0090$ at pass@1 ($[-.0009,+.0188]$), $+.0195$ at pass@8
($[+.0042,+.0352]$), and $+.0235$ at pass@16
($[+.0065,+.0415]$). On the 100 queries with the lowest base-policy
solvability, the pass@16 contrast is $+.0739$ ($[+.0129,+.1371]$).
The single-seed comparison therefore extends the low-versus-high demand
ordering to Qwen2.5. The two presentation orders produce similar endpoints
at the tested 1:1 mixture.

\subsection{Cross-Benchmark Evaluation on MathVista}
\label{app:mathvista}

We evaluate the base policy and the early $D_1/D_4$ step-20 endpoints
from all three training seeds on all 1,000 MathVista testmini queries
\citep{lu2024mathvista}.
Each policy generates one response per query using temperature $1.0$,
top-$p=.95$, top-$k=20$, a 16,384-token response cap, and the same
evaluation seed.
We extract the last boxed answer and apply MathVista's answer
normalization and exact comparison.
We find no exact matches in normalized question text or image SHA-256
hashes between the 160 early-intervention training queries and
MathVista testmini.

\begin{table}[!t]
\centering
\small
\caption{\textbf{MathVista results across three training seeds.}
Qwen3-VL-2B-Thinking early-intervention endpoints at step 20.
Each policy is evaluated on the same 1,000 testmini queries with one
sampled response per query and a fixed 16K cap.}
\label{tab:app-mathvista}
\setlength{\tabcolsep}{8pt}
\renewcommand{\arraystretch}{1.1}
\begin{tabular}{@{}lrrr@{}}
\toprule
Training seed & $D_1$ accuracy (\%) & $D_4$ accuracy (\%)
& $D_1-D_4$ (pp) \\
\midrule
1 & 70.30 & 67.90 & $+2.40$ \\
2 & 69.50 & 67.90 & $+1.60$ \\
3 & 70.10 & 69.30 & $+0.80$ \\
\midrule
Mean & 69.97 & 68.37 & $+1.60$ \\
\bottomrule
\end{tabular}
\end{table}

Table~\ref{tab:app-mathvista} shows higher accuracy for $D_1$ in all
three training seeds, with differences of $+2.4$, $+1.6$, and $+0.8$
percentage points.
Mean accuracy is $69.97\%$ for $D_1$ and $68.37\%$ for $D_4$.
The mean paired difference is $+1.60$ pp, with a 95\% $t$ confidence
interval of $[-0.39,+3.59]$ pp across the three training seeds.
The ordering matches the early intervention on the ViRL39K held-out panel.
For reference, the base policy achieves $68.70\%$ in its single evaluation.

The difference is accompanied by both better parsing and higher accuracy
among parseable responses.
Averaged across seeds, the parse-failure rate is $5.63\%$ for $D_1$
and $6.33\%$ for $D_4$, while accuracy among parseable responses is
$74.15\%$ and $72.99\%$, respectively.
Mean response length is slightly lower for $D_1$: 3,959 versus 4,036 tokens.
Thus, its higher accuracy does not come with greater evaluation-time
generation on average.
\section{Allocation Control Across Seeds and Models}
\label{app:controller-full}

We first report the three-seed Qwen comparison and the MiMo experiment
used in the main text. A separate single-run calibration then provides
the sampler implementation and retrospective-oracle reference.

\subsection{Three-Seed Qwen and MiMo Controller Results}
\label{app:revision-controller}

The Qwen controller comparison covers steps 41--80, with 64 accepted
groups per update, five rollouts per group, and a 16K training cap.
Each EMA arm shares its corresponding step-40 starting policy with the
Standard comparison. Seed 1 uses the Standard continuation; seeds 2
and 3 use Standard continuations with the data sampler reset at branching.
Step 80 was selected after evaluation-horizon checks.
Branch costs exclude the shared prefix, external profiling, evaluation,
and abandoned attempts.
Table~\ref{tab:revision-controller-seeds} gives the allocation and cost
of each seed.

\begin{table}[!t]
\centering\small
\caption{\textbf{Qwen controller allocation by seed.}
Steps 41--80; 2,560 optimizer groups per arm. TV measures distance from
uniform shares; generation counts all candidates.}
\label{tab:revision-controller-seeds}
\setlength{\tabcolsep}{5pt}
\begin{tabular}{@{}llrrrrrr@{}}
\toprule
Seed & Policy & $D_1$ (\%) & $D_2$ (\%) & $D_3$ (\%) & $D_4$ (\%) & TV & Gen. (M) \\
\midrule
1 & Standard & 14.10 & 20.47 & 26.68 & 38.75 & .1543 & 227.72 \\
  & EMA & 20.51 & 23.63 & 26.88 & 28.98 & .0586 & 227.31 \\
2 & Standard & 13.32 & 20.59 & 26.33 & 39.77 & .1609 & 194.77 \\
  & EMA & 19.53 & 23.28 & 27.62 & 29.57 & .0719 & 188.85 \\
3 & Standard & 13.24 & 20.27 & 25.90 & 40.59 & .1648 & 217.56 \\
  & EMA & 19.73 & 23.67 & 26.80 & 29.80 & .0660 & 196.12 \\
\bottomrule
\end{tabular}
\end{table}

Drift reduction is $62.0\%$, $55.3\%$, and $60.0\%$ across the three
seeds. Their mean reduction is $59.1\%$, and the mean within-seed
generation-token ratio is $0.956$.
For the three Qwen controller branches over steps 41--80, the total
training-generation counts are 640.05M tokens for Standard and 612.29M
for EMA. Their per-seed means are 213.3M and 204.1M.
Under Adaptive evaluation, mean EMA-minus-Standard differences at
pass@$1/8/16$ are $+0.49$, $+0.74$, and $+1.33$ pp.
Pass@$8$ and pass@$16$ favor EMA in every seed.
The respective training-seed intervals are $[-1.23,+2.22]$,
$[-1.23,+2.71]$, and $[-1.85,+4.52]$ pp.

Under fixed 16K, the pass@$1$ difference is $-0.46$ pp
$[-0.84,-0.09]$, with a decrease in each seed.
Pass@$8$ and pass@$16$ differences are $+0.24$ pp
$[-1.77,+2.25]$ and $+0.50$ pp $[-1.74,+2.74]$.
The observed performance contrast therefore depends on the evaluation
protocol, while allocation control is reproduced in every training seed.
Table~\ref{tab:revision-controller-details} reports both evaluations
alongside the corresponding training allocation and cost.

\begin{table}[!t]
\centering
\small
\caption{\textbf{Allocation and evaluation details for the three-seed controller study.}
Qwen3-VL-2B-Thinking. Allocation and cost cover steps 41--80;
performance uses the step-80 checkpoints.
Accepted shares and TV are mean $\pm$ sample SD across three training seeds;
generation tokens and performance are seed means.
Differences are EMA minus Standard, with paired-training-seed 95\% $t$
intervals, computed before rounding.
Appendix~\ref{app:revision-evaluation} defines Adaptive evaluation,
which was added after inspecting the fixed-16K results.}
\label{tab:revision-controller-details}
\setlength{\tabcolsep}{2pt}
\renewcommand{\arraystretch}{1.08}
\scriptsize
\begin{tabular*}{\linewidth}{@{\extracolsep{\fill}}lrrrrrrrrr@{}}
\toprule
Sampling & $D_1$ & $D_2$ & $D_3$ & $D_4$ & TV & Gen. (M)
& pass@1 & pass@8 & pass@16 \\
\midrule
\multicolumn{10}{l}{\emph{Fixed 16K}} \\
Standard & $13.6\pm0.5$ & $20.4\pm0.2$ & $26.3\pm0.4$ & $39.7\pm0.9$
& $0.160\pm0.005$ & 213.3 & 63.27 & 84.06 & 86.67 \\
EMA & $19.9\pm0.5$ & $23.5\pm0.2$ & $27.1\pm0.5$ & $29.5\pm0.4$
& $0.065\pm0.007$ & 204.1 & 62.81 & 84.30 & 87.17 \\
\midrule
\multicolumn{10}{l}{\emph{Adaptive}} \\
Standard & $13.6\pm0.5$ & $20.4\pm0.2$ & $26.3\pm0.4$ & $39.7\pm0.9$
& $0.160\pm0.005$ & 213.3 & 67.58 & 85.22 & 87.17 \\
EMA & $19.9\pm0.5$ & $23.5\pm0.2$ & $27.1\pm0.5$ & $29.5\pm0.4$
& $0.065\pm0.007$ & 204.1 & 68.08 & 85.97 & 88.50 \\
\bottomrule
\end{tabular*}
\par\vspace{2pt}
\parbox{\linewidth}{\scriptsize
Accepted shares and pass@$k$ are percentages. Allocation and training cost
are repeated because both evaluations use the same trained checkpoints.
EMA-minus-Standard differences at pass@$1/8/16$, in pp with 95\% CIs:
\textit{Fixed 16K}: $-0.46\;[-0.84,-0.09]$,
$+0.24\;[-1.77,+2.25]$, $+0.50\;[-1.74,+2.74]$.
\textit{Adaptive}: $+0.49\;[-1.23,+2.22]$,
$+0.74\;[-1.23,+2.71]$, $+1.33\;[-1.85,+4.52]$.}
\end{table}

The MiMo comparison uses one seed and the 1,064-query pool.
Both Standard and EMA reset the sampler at the step-40 branch and train
60 further updates with 32 accepted groups each.
EMA reduces TV from $.065625$ to $.006250$, a $90.5\%$ reduction.
Candidate response tokens fall from 17,303,713 to 16,085,038, or $7.0\%$.
Logged training-step time falls from 4.80 to 4.57 hours.
The pass@$1$ difference is $+0.08$ pp $[-0.59,+0.72]$ under fixed 8K.
Table~\ref{tab:revision-controller-mimo} reports allocation, cost, and
held-out performance. Its intervals use paired evaluation queries for
this single trained-policy pair.

\begin{table}[!t]
\centering\small
\caption{\textbf{Allocation control in MiMo-VL-SFT-7B.}
One seed, steps 41--100; 1,920 accepted groups per arm, with both samplers
reset at branching. TV measures distance from uniform; generation counts
all candidates. Fixed 8K performance differences are EMA minus Standard,
with paired-query 95\% intervals.}
\label{tab:revision-controller-mimo}
\setlength{\tabcolsep}{2.5pt}
\begin{tabular*}{\linewidth}{@{\extracolsep{\fill}}lrrrrrrrrr@{}}
\toprule
Sampling & $D_1$ & $D_2$ & $D_3$ & $D_4$ & TV & Gen. (M)
& pass@1 & pass@8 & pass@16 \\
\midrule
Standard & 20.05 & 23.39 & 25.57 & 30.99 & .06563 & 17.30 & 77.70 & 89.05 & 90.50 \\
EMA & 24.69 & 24.69 & 25.10 & 25.52 & .00625 & 16.09 & 77.78 & 88.49 & 90.25 \\
\bottomrule
\end{tabular*}
\par\vspace{2pt}
\parbox{\linewidth}{\footnotesize Accepted shares and pass@$k$ are percentages.
EMA-minus-Standard differences at pass@$1/8/16$, in pp with 95\% query intervals:
$+0.08\;[-0.59,+0.72]$, $-0.56\;[-1.59,+0.37]$, and
$-0.25\;[-1.50,+1.00]$.}
\end{table}

\subsection{Single-Run Calibration and Implementation}
\label{app:revision-original-interventions}

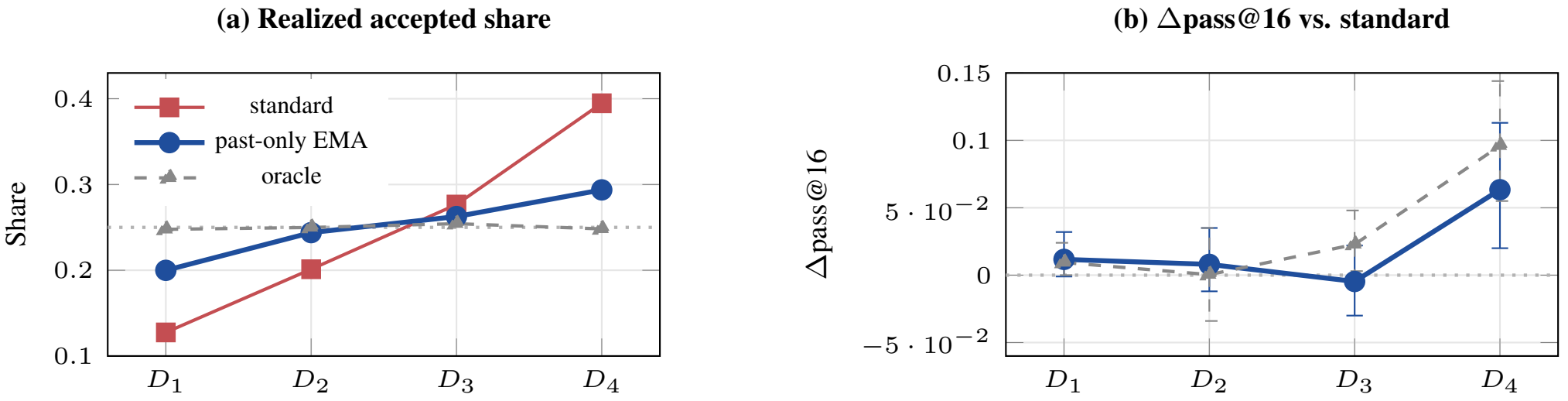
\begin{figure}[!t]
\centering
\definecolor{ctrlStd}{HTML}{C44E52}
\definecolor{ctrlEma}{HTML}{1F4E9C}
\definecolor{ctrlOra}{HTML}{888888}
\pgfplotsset{ctrlaxis/.style={
  width=.94\linewidth,height=4.0cm,
  xmin=.6,xmax=4.4,xtick={1,2,3,4},
  xticklabels={$D_1$,$D_2$,$D_3$,$D_4$},
  tick label style={font=\tiny},label style={font=\scriptsize},
  title style={font=\scriptsize\bfseries},
  grid=major,grid style={draw=gray!20},
  legend style={font=\tiny,draw=none,fill=white,row sep=-1pt}}}
\begin{minipage}[t]{.48\linewidth}\centering
\begin{tikzpicture}
\begin{axis}[ctrlaxis,title={(a) Realized accepted share},
  ylabel={Share},ymin=.10,ymax=.43,
  legend style={at={(.02,.98)},anchor=north west}]
\addplot[gray!60,dotted,thick,forget plot] coordinates {(.6,.25) (4.4,.25)};
\addplot[ctrlStd,thick,mark=square*] coordinates
  {(1,.1275) (2,.2012) (3,.2766) (4,.3947)};
\addlegendentry{standard}
\addplot[ctrlEma,very thick,mark=*] coordinates
  {(1,.1999) (2,.2439) (3,.2626) (4,.2937)};
\addlegendentry{past-only EMA}
\addplot[ctrlOra,dashed,thick,mark=triangle*] coordinates
  {(1,.2477) (2,.2499) (3,.2543) (4,.2482)};
\addlegendentry{oracle}
\end{axis}
\end{tikzpicture}
\end{minipage}\hfill
\begin{minipage}[t]{.48\linewidth}\centering
\begin{tikzpicture}
\begin{axis}[ctrlaxis,title={(b) $\Delta$pass@16 vs. standard},
  ylabel={$\Delta$pass@16},ymin=-.06,ymax=.15,ytick={-.05,0,.05,.10,.15}]
\addplot[gray!60,dotted,thick,forget plot] coordinates {(.6,0) (4.4,0)};
\addplot[ctrlEma,very thick,mark=*,error bars/.cd,y dir=both,y explicit]
  table[x=D,y=mean,y error plus=upper,y error minus=lower] {
D mean upper lower
1 .0117 .0203 .0127
2 .0080 .0270 .0200
3 -.0047 .0267 .0253
4 .0634 .0496 .0434
};
\addplot[ctrlOra,dashed,thick,mark=triangle*,error bars/.cd,y dir=both,y explicit]
  table[x=D,y=mean,y error plus=upper,y error minus=lower] {
D mean upper lower
1 .0094 .0146 .0094
2 .0004 .0346 .0344
3 .0228 .0252 .0198
4 .0960 .0480 .0410
};
\end{axis}
\end{tikzpicture}
\end{minipage}
\caption{\textbf{Single-run controller calibration.}
Qwen3-Thinking, step 100; 32 evaluation rollouts per query.
\textbf{(a)} Accepted shares; the dotted line is the uniform target.
EMA uses past observations; the oracle is fitted in-sample.
\textbf{(b)} Held-out differences with asymmetric query-paired 95\% intervals.}
\label{fig:controller-appendix}
\end{figure}

This separate Qwen3 Standard/Oracle/EMA experiment evaluates step 100
with 32 responses per query. It uses one training run per arm and is
distinct from the step-80 three-seed study above.
Figure~\ref{fig:controller-appendix} shows its accepted shares and
held-out performance differences.

\paragraph{Implementation.}
For demand quartile $b$, the sampler assigns a proposal multiplier proportional
to $1/\max(\widehat A_b,.05)$ and caps any quartile's candidate share at
$.45$. The acceptance estimate uses an EMA half-life parameter of 15 and a
1,024-row allocation window, approximately 4.3 optimizer steps, initialized
from the common steps 1--40. Static and EMA arms use the same expanded-multiset,
without-replacement sampler; fractional slots are assigned by seeded
stochastic rounding. Multipliers are read when the next iterator is constructed,
creating a one-window lag and preventing a window from affecting its own
candidate sampling.

\paragraph{Past acceptance predicts the next accepted mixture.}
\label{app:change-measure}
For each five-step window, we predict its accepted mixture by normalizing the
product of its observed candidate shares and acceptance rates estimated from
preceding windows. Under Qwen3 standard filtering, this predictor reduces mean
total-variation error from $.1726$ for a candidate-share-only baseline to
$.0431$, a $75.0\%$ reduction. The paired window-bootstrap 95\% interval for
the absolute reduction is $[+.1161,+.1430]$, and predicted and realized
bin-window shares correlate at $.982$.

The corresponding past-only check on the EMA arm gives error $.0448$ and
correlation $.810$. An independent replay of the inverse-acceptance rule
approximates the observed EMA candidate composition with mean error $.0257$.
The archived replay uses five-step windows to approximate the original
4.3-step update cadence and is therefore a consistency check rather than a
bit-for-bit reproduction. The tested temporal and binning choices retain the pattern: ten- and twenty-step windows preserve the same ordering, while drift
over two, four, and eight bins ranges only from $.0986$ to $.1013$ for Qwen2.5
and remains $.1678$ for Qwen3 over the full standard trajectories.

\paragraph{Realized allocation and cost.}
The static oracle derives fixed candidate-proposal probabilities from
acceptance rates measured in the completed standard run over the scored
window, then applies them in a separate training arm. Its calibration is
therefore in-sample with respect to that standard-run window, making it a
controllability reference rather than a deployable baseline. A controller
frozen after step 40 removes only 57\% of
the oracle correction even though the rank ordering of bin acceptance is
stable; the level of acceptance continues to fall. The past-only EMA tracks
that changing level and reduces TV-to-uniform from $.1713$ to $.0562$, removing
$67.2\%$ of drift over post-branch optimizer steps 41--100. It uses
$1.02\times$ the generated response tokens and $1.01\times$ the wall time of
standard filtering; the corresponding oracle ratios are $.95\times$ and
$.94\times$. Table~\ref{tab:calibration} reports the realized shares, costs,
and aggregate evaluation results.

\paragraph{Where the coverage gain appears.}
Evaluation quartiles are formed by applying the same Qwen3-VL-4B probe to the
held-out panel. EMA's pass@16 gain is largest in $D_4$, whose training share is
reduced from $.3947$ to $.2937$: $+.0634$ with query-paired 95\% interval
$[+.020,+.113]$. The $D_1$ effect is $+.0117$ $[-.001,+.032]$. Regressing the
per-query effect on continuous log demand gives $+.0207$ $[+.005,+.038]$ for
EMA and $+.0339$ $[+.019,+.051]$ for the oracle. This is a consequence of the
joint redistribution, not identification of one stratum's direct causal
effect. All intervals are query-paired and condition on this single controller
run; all policies use the same 400-query ordering and binary scorer.

\paragraph{Qwen2.5 calibration.}
Static calibration under the Qwen2.5 token-mean setting reduces exposure
imbalance from $.1973$ to $.0421$ (79\%) while increasing generated tokens from
83.5M to 85.0M (1.8\%). Relative to standard filtering, pass@1 changes by
$-.0081$ $[-.024,+.008]$ and pass@8 by $+.0233$
$[+.0033,+.0433]$. These arms retain the $D_{\mathrm{succ}}$ partition used to construct
their training-time sampler.

These experiments show that a chosen accepted distribution can be
approached despite unequal filter-pass rates. Equal shares provide a clear
diagnostic target; learning utility can then be measured for other chosen
allocations using the same control mechanism.

\begin{table}[!t]
\centering
\small
\caption{\textbf{Original single-run controller calibration.}
Qwen3, steps 41--100; step-100 evaluation with 32 rollouts per query.
Token ratios are relative to Standard. The oracle uses acceptance from
the scored window.}
\label{tab:calibration}
\setlength{\tabcolsep}{3pt}
\begin{tabular*}{\linewidth}{@{\extracolsep{\fill}}lrrrrrrrrr@{}}
\toprule
Sampling & $D_1$ & $D_2$ & $D_3$ & $D_4$ & Drift removed
& Gen. tokens & pass@1 & pass@8 & pass@16 \\
\midrule
Standard & $12.8\%$ & $20.1\%$ & $27.7\%$ & $39.5\%$
& --- & $1.00\times$ & $.5953$ & $.8083$ & $.8401$ \\
Oracle & $24.8\%$ & $25.0\%$ & $25.4\%$ & $24.8\%$
& $97.5\%$ & $.95\times$ & $.6279$ & $.8409$ & $.8723$ \\
EMA & $20.0\%$ & $24.4\%$ & $26.3\%$ & $29.4\%$
& $67.2\%$ & $1.02\times$ & $.6035$ & $.8227$ & $.8597$ \\
\bottomrule
\end{tabular*}
\end{table}

\end{document}